\documentclass[letterpaper]{article} 
\usepackage{aaai2027}  
\copyrighttext{To appear in Proceedings of the AAAI Conference on Artificial Intelligence (AAAI-27) Main Technical Track}
\usepackage[hyphens]{url}  
\usepackage{graphicx} 
\usepackage{natbib}  
\usepackage{caption} 
\usepackage{algorithm}
\usepackage{algorithmic}

\usepackage{newfloat}
\usepackage{multirow}
\usepackage{listings}
\usepackage{amsmath,amssymb}
\DeclareCaptionStyle{ruled}{labelfont=normalfont,labelsep=colon,strut=off} 
\floatstyle{ruled}
\newfloat{listing}{tb}{lst}{}
\floatname{listing}{Listing}

\usepackage{booktabs}

\title{FLEX: Online Polygon Exploration on Grids via Flow Matching}
\author {
    Piyush Kumar\textsuperscript{\rm 1},
    Volkan Isler\textsuperscript{\rm 1}
}
\affiliations {
    \textsuperscript{\rm 1}The University of Texas at Austin
    \\pk24295@my.utexas.edu
}

\newif\ifcomments
\commentsfalse    
\ifcomments
    \newcommand{\vtxt}[1]{{\color{red}\small #1}}
    \newcommand{\pk}[1]{{\color{blue}\small #1}}
\else
    \newcommand{\vtxt}[1]{}
    \newcommand{\pk}[1]{}
\fi

\begin{document}

\maketitle

\begin{abstract}
The Watchman Route Problem (WRP) asks for the shortest path from which an agent can observe every location in a given environment. In the online version of the problem, the map is unknown in advance. The agent must explore while deciding where to move next from what it has seen so far. It is a fundamental problem in computational geometry and robotics with applications to surveillance and search-and-rescue.
A practical heuristic for WRP is frontier-based exploration, which repeatedly steers the agent toward the nearest boundary between seen and unseen parts of the workspace. In recent years, research efforts focused on deep reinforcement learning to improve exploration. 
 In this work, we introduce  \textbf{Fl}ow-based \textbf{Ex}ploration (FLEX), a  generative approach that casts next-move selection as image-space path prediction. Conditioned on the agent's current partial observations, including the known obstacles, the agent's position, and the unexplored region, the rectified flow model (a straight line instance of flow matching) generates a heatmap representing probable exploration paths.
FLEX is trained purely by flow matching against near-optimal offline
coverage paths. Its supervision target is a discounted trajectory
heatmap (comet-tail) that encodes several future steps of the route and
direction, rather than only the next cell. Across grid environments with varying sizes and vision ranges, FLEX consistently outperforms both classical heuristics and reinforcement learning baselines. It achieves a mean competitive ratio between 1.12 and 1.30 relative to near-optimal offline coverage paths, compared with 1.25 to 1.40 for the strongest learned baselines.
\end{abstract}

\begin{links}
    \link{Code}{https://github.com/mepiyush2000/wrp}
    \link{Datasets}{https://huggingface.co/datasets/mepiyush2000/flex}
\end{links}

\section{Introduction}
\label{sec:introduction}

Autonomous agents must often operate in environments that are unknown a
priori. For example, a robot might look for survivors in a building whose floor-plan is unknown or significantly changed in the aftermath of a disaster. 
The objective is to observe every
location while minimising the total distance travelled.
Formally, this is the \emph{Watchman Route Problem} (WRP), which seeks
the shortest route from which every point in the environment is visible.
The offline WRP, a classical problem in computational geometry, assumes
the complete map is available beforehand. The \emph{online} WRP instead
reflects exploration settings where the environment is initially unknown.
The agent must commit to each move under partial observability, using
only the information gathered so far.

\vtxt{we should mention that the offline problem can be solved in polynomial time for polygons without holes and it is NP complete for polygons with holes. For the online version, the only result I know is Hoffman which gives a constant competitive ratio algorithm for polygons with no holes.} \pk{done}

The offline WRP is solvable in polynomial time for polygons without
holes~\cite{chin1988optimum}, but is NP-hard once holes are present~\cite{mitchell2013approximating}. Exact grid solvers formulate it as a heuristic search
and guarantee optimality ~\cite{seiref2020wrp}, but scale as $\mathcal{O}(n^2 2^n)$, confining
them to small grids and ruling them out as online
planners. The online setting is harder, where the
agent cannot see the full map, so no global route can be precomputed,
and each move is committed under uncertainty~\cite{hoffmann2001polygon}. Practical exploration
therefore relies on heuristics. Frontier-based methods drive the agent
toward the boundary of the unknown~\cite{yamauchi1997}. They are fast and
simple, but myopic. A more recent line uses deep reinforcement learning
to learn exploration policies from
experience~\cite{li2020drl,chen2019selflearning,cao2023ariadne}, but
these rely on complex networks and hand-tuned rewards, can be unstable to
train, and typically output only the next waypoint. The field is thus
split between methods that are simple but short-sighted and methods that
explore well but hard to train.

\begin{figure}[!t]
    \centering
    \includegraphics[width=\columnwidth]{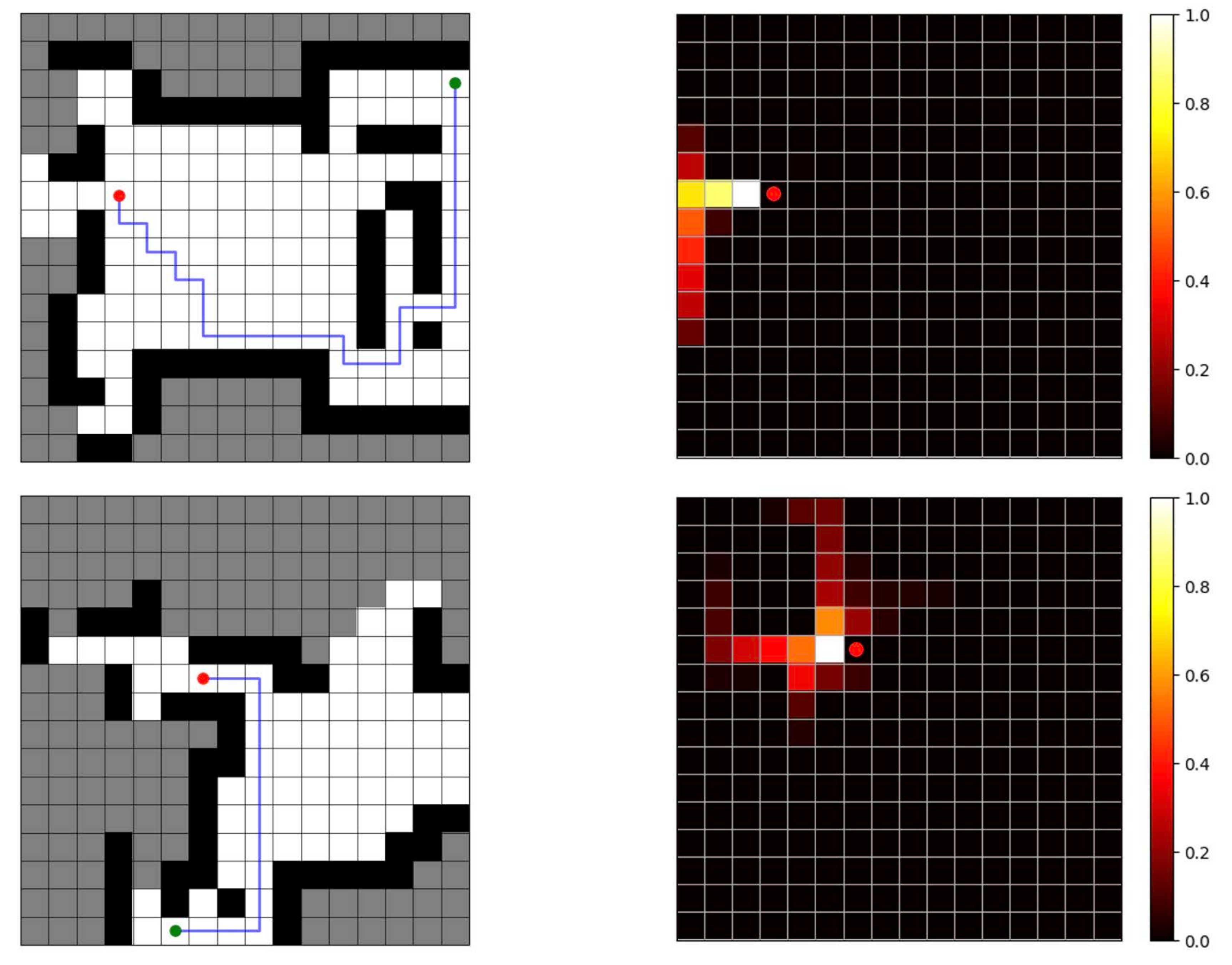}
    \caption{Example FLEX predictions at two instances. \textbf{Left:}
    the agent's observation, free space (white), known obstacles
    (black), and unseen fog (grey), with start (green), current
    position (red) and path so far (blue).
    \textbf{Right:} the predicted path heatmap, scoring each cell by the model's belief that an optimal route passes through it within
    the next 8 steps. The prediction forms a ``comet tail'': brightest at
    the immediate next cell and fading ahead. Each heatmap is averaged over $n=8$ samples of $N=10$ Euler steps of flow-matching model. At a decision point (bottom), the mass spreads across several plausible directions, showing the multiple routes the model represents.}
    \label{fig:multimodality}
\end{figure}

We ask whether the global intuition of an optimal route can be captured
with supervised learning. To capture possible future outcomes, our method outputs a distribution over possible trajectories using flow matching. We
then use the learned distribution as a prior for online decisions. We
introduce \textbf{FLEX} (\textbf{Fl}ow-based \textbf{Ex}ploration), which reframes
next-move selection as \emph{image-space path prediction}. At each step,
the agent's partial observation is encoded as a stack of grid-sized
channels. This observation consists of the known obstacles, the agent's
own position, and the unexplored region. A conditional \emph{rectified
flow} model then generates a heatmap over the grid, indicating where an
optimal route would travel next. Rectified flow is the straight-line
instance of flow matching \cite{liu2023rectified,lipman2023flowmatching}.
It transports noise to the target along nearly linear trajectories, so
high-quality heatmaps are produced in only a handful of ODE steps. This makes it practical to re-query the model at every replanning
step of a receding-horizon controller. Because the
model is generative rather than regressive, it also represents the
\emph{multi-modality} of exploration. At a genuine decision point, it
lights up all plausible route branches, each with a probability score,
rather than collapsing to a blurred average (Figure~\ref{fig:multimodality}).

We evaluate FLEX across three regimes (Table~\ref{tab:regimes}, Section~\ref{sec:datasets}) of varying difficulty. 
FLEX achieves a mean competitive ratio of $1.12$ to $1.30$ relative to
near-optimal offline paths. Our results amount to the reduction of the competitive  ratio by $8-10\%$ over the
strongest learned baseline. The main contributions of this work are:

\begin{itemize}
    \item We formulate online exploration as image-space path
    prediction. We learn it with conditional rectified flow matching. A
    network conditioned on the agent's partial observation generates a
    heatmap of an optimal route, which a greedy planner follows.

    \item We introduce a comet-tail supervision target. Rather than
    labelling only the next step, we paint the next several steps of the
    optimal route with exponentially decaying weight. This gives the
    model a forward-looking training signal.

    \item We evaluate on grid environments of three difficulty levels.
    Our method attains a lower mean competitive ratio
    (Eq.~\eqref{eq:mcr}) than frontier-based and reinforcement-learning
    baselines, with a tighter spread of per-instance ratios.

    \item We release our online exploration datasets for all three difficulty
    levels, each with its near-optimal solved path.

\end{itemize}

\section{Related Work}
\label{sec:related_work}

\paragraph{Classical Exploration.}
Most classical planners are frontier or sampling-based. Frontier
methods drive the robot toward the boundary between known and unknown
space, often scoring candidates by information gain versus travel
cost~\cite{yamauchi1997, gonzalezbanos2002, isler2003local,holz2010}.
Sampling-based methods grow random trees to select
viewpoints~\cite{bircher2016nbvp, sun2022adadetector, cao2021tare}.
These planners are fast and widely used, but myopic.  A separate line solves
the offline WRP, abstracting the map into
line-of-sight clusters and using spanning-tree or traveling-salesman
relaxations as heuristics~\cite{seiref2020wrp,
yaffe2021suboptimal}. These solvers are near-optimal but offline and
intractable at scale. We use them not for planning, but to generate the
routes that supervise our model.

\paragraph{Learning-Based Exploration.}

Learning-based methods use policies learned from the experience.  Early approaches trained convolutional or graph
networks, often by reinforcement learning, to predict an informative
sensing action directly from the partial map~\cite{bai2017deepsupervised,
chen2019selflearning, li2020drl, tai2016qlearning}. A
parallel line learns exploration end-to-end with neural spatial or
topological memory~\cite{chaplot2020neuralslam, chaplot2020topological}.

A dominant recent direction formulates exploration as sequential
decision-making on a graph of the partial map, and uses graph neural
networks or attention with deep reinforcement learning to reason over
the topological structure of explored space~\cite{cao2023ariadne,
chen2020gnn}. A related line explicitly
predicts the layout of unseen regions with a generative model, then
plans over the completed map to improve information
gain~\cite{shrestha2019mapprediction, caolargescale2024}. By anticipating
what unexplored regions may contain, they explore more efficiently than
classical heuristics. However, they rely on complex graph encoders and
carefully shaped rewards, reinforcement learning can be unstable to
train, and most output only the next waypoint with little explicit
long-term intent.

\paragraph{Generative Planning.}

Generative models predict an explicit path rather than a single action.
Diffusion models pioneered this view, formulating trajectory planning as
a denoising process over the full trajectory and generating diverse,
multimodal plans conditioned on task goals~\cite{janner2022diffuser,
carvalho2023mpd, chi2023diffusionpolicy}.
Their main limitation is that sampling requires many iterative denoising
steps. Flow matching provides a more direct alternative, learning a
velocity field that transports noise to data along nearly straight
paths~\cite{lipman2023flowmatching, liu2023rectified}. This efficiency has made
it attractive for trajectory planning in driving, and local navigation~\cite{nguyen2025flowmp, chisari2024flowmatching,
mizuta2025cfmmpc}.

Closest to our setting, DARE trains a diffusion policy on optimal
demonstrations to generate exploration paths~\cite{cao2025dare}. FLEX
shares this use of optimal offline supervision, but differs in model and
output. DARE generates action sequences with a diffusion policy over a
graph encoder, whereas FLEX generates a path heatmap in image space with
a compact flow-matching network. While flow matching has been applied to trajectory planning in manipulation and driving, we are not aware of prior work applying it to online exploration. To our knowledge, FLEX is the first flow-matching approach to online grid exploration.

\section{Problem Definition}
\label{sec:problem_definition}

We consider exploration on two-dimensional occupancy grid $G$ of size
$H \times W$. Each cell is either \emph{free} or an \emph{obstacle}.
Free cells are traversable and must be observed. Obstacles block both
movement and sight. We write $\mathcal{F}$ for the set of free cells and
$\mathcal{O}$ for the obstacles. Polygons with holes arise naturally, as
obstacle regions enclosed by free space (Figure \ref{fig:multimodality}).\vtxt{would be good to add a figure}\pk{I think Fig 4 is sufficient}\vtxt{OK, but you have to refer to it and  move it up to here}

The agent occupies one free cell at a time. It moves on the 4-connected
lattice, stepping to a free cell above, below, left, or right. We assume
the free space is connected, so every free cell is reachable. We also
assume the agent's start cell is known.\vtxt{do we need this assumption? $\leftarrow$. Since the environment is unknown, can't we just set the initial cell to zero?}\pk{Yes we can set, but in our experiments I have chosen start randomly which is not always 0,0. Let me know if you think we should remove this assumption ?} Under LOS4 visibility, we assume walls are grazed. Obstacle cell directly above, below, left, or right of an observed free cell is marked observed.
\pk{Q.grazing assumption is mentioned here} \vtxt{This is fine but ``orthogonally adjacent" is an unclear phrase} \pk{used left, right, above below}

\paragraph{Visibility.} A cell $q$ is visible from cell $p$ if it lies within the agent's
sensing pattern and no obstacle blocks the line between them. We study
two sensing models. \textbf{LOS4} casts sight along the four cardinal
rays from $p$. Each ray stops at the first obstacle, giving a
cross-shaped field of view. \textbf{Circular} casts sight to the
surrounding cells using ray tracing, again stopping each ray
at the first obstacle, giving an area-filling field of view. 

Sensing may be \emph{unbounded} or \emph{bounded} to a radius $r$.
We denote by $V(p)$ the cells observed from $p$, and by
$V(P) = \bigcup_{p \in P} V(p)$ the cells observed along a path $P$.

\paragraph{Offline WRP.} In the offline setting the map is fully known. The \emph{Watchman Route
Problem} asks for a shortest path $P$ from the start cell that observes
every free cell:
\begin{equation}
    \min_{P}\ \operatorname{len}(P)
    \quad \text{s.t.} \quad
    \mathcal{F} \subseteq V(P),
\end{equation}
where $\operatorname{len}(P)$ is the number of steps in $P$. The offline
optimum is our benchmark for online performance. It serves as our ground truth training data.

\paragraph{Online Exploration.} In the online setting the map is unknown at
the outset, and the agent discovers it as it moves. At step $t$, after
following a path $P_t$ from the start, its knowledge consists of the
observed-free cells, the observed-occupied cells, and its current
position. All other cells are \emph{unseen}. A \emph{frontier} is an
observed-free cell 4-adjacent to at least one unseen cell, marking the
boundary between the known region and the fog. The agent's task is to
reach full coverage with as short a path as possible.

\paragraph{Evaluation Metric.} We measure online performance by the mean of per-instance
\emph{competitive ratio} (MCR) over a test set of
$M$ grids, the average of each instance's online path length divided
by its offline-optimal path length on the fully revealed map:
\begin{equation}
    MCR =
    \frac{1}{M} \sum_{i=1}^{M}
    \frac{\operatorname{len}(P_{\text{online}}^{\,i})}
         {\operatorname{len}(P_{\text{offline}}^{*,\,i})}.
     \label{eq:mcr}
\end{equation}
A lower ratio is better and  $1.0$ is optimal. Computing
$P_{\text{offline}}^{*}$ exactly is intractable on larger grids, so where
needed we substitute a sub-optimal offline path. The same reference
path is used for every method on a given instance, so comparisons stay
fair. Unlike the classical competitive ratio, a worst case over all inputs,
MCR is an average over a finite test set and reflects average rather
than worst-case performance. Alongside MCR we also show the distribution of
per-instance ratios across polygons, whose spread and tail reveal how
often a method explores badly.
\vtxt{this last part requires more care. 1) CR is defined as $max_\sigma \frac{A(\sigma)}{OPT(\sigma)}$ where $\sigma$ varies over all input polygons, and $A(\sigma)$ is the performance of the online algorithm on this input..After you defined it this way, replace the domain with a dataset. But are you taking the average (ie. replace max it avg) or still taking the max? } \pk {Corrected it. Renamed it to MCR (Mean Competitive Ratio)}
\vtxt{sounds good. You may want to add a line contrasting it with the standard (max) definition. \pk{done}}

\section{Method}
\label{sec:method}

FLEX treats online exploration as conditional path prediction on the
grid. At each step, instead of scoring frontiers, we ask a generative model what an optimal coverage route
through the current environment looks like, given only what the agent has
observed. The model returns a heatmap over $G$, and the agent moves
along it (Figure~\ref{fig:multimodality}).

The system has three components. An offline solver computes near-optimal
watchman routes on known maps, which serve as supervision. A
conditional flow-matching model (Figure~\ref{fig:inference}) learns the distribution of these routes
from partial observations. An online planner queries the model at each
step and commits to a move. Only the planner runs at deployment. The
solver is used solely to produce training data.

\subsection{State Encoding and Training Targets}
The agent state defined in (Section~\ref{sec:problem_definition}) is encoded as three binary channels
over $G$: observed obstacles $c_1$, the unseen region $c_2$, and the
one-hot agent position $c_3$. We stack them into a context tensor
$c = [c_1, c_2, c_3] \in \{0,1\}^{3 \times H \times W}$. This encoding
contains only information available online and does not assume
the unseen region.

The model outputs a single-channel heatmap $\hat{x}_1 \in [0,1]^{H \times
W}$ assigning each cell a score for how likely an optimal route is to
pass through it next. An action is a move to a free 4-neighbor of the
current cell; the planner (Section~\ref{subsec:online_inference_and_planning}) selects it from $\hat{x}_1$.

\paragraph{Comet-Tail Supervision Target.}

A one-hot target marking only the next route cell discards the route's
direction and gives no signal beyond a single step. We instead
supervise with a \emph{discounted trajectory heatmap}, which we call a
\emph{comet tail}. Rather than marking a single cell, it paints the next
$K$ steps of the offline route with exponentially decaying intensity.
Formally, given the offline route and the agent's current position, the
cell $k$ steps ahead is assigned the value $\gamma^{k}$ for a decay
factor $\gamma \in (0,1)$, taking the maximum where the route revisits a
cell:
\begin{equation}
    x_1(u) = \max_{\,1 \le k \le K}
    \left\{ \gamma^{k-1} \;:\; u = P^{*}_{\text{off}}[t{+}k] \right\},
\label{eq:comet_tail}
\end{equation}
where $P^{*}_{\text{off}}[t{+}k]$ is the route cell $k$ steps after
current position and $x_1(u)=0$ for cells not on this segment. The
brightest cell is the immediate next move and the decaying tail encodes where the route is heading (Figure~\ref{fig:multimodality}). This gives a smooth target that is easier to fit than isolated one-hot labels and transfers across many similar states visited in an episode.

\begin{figure}[t]
    \centering
    \includegraphics[width=\columnwidth]{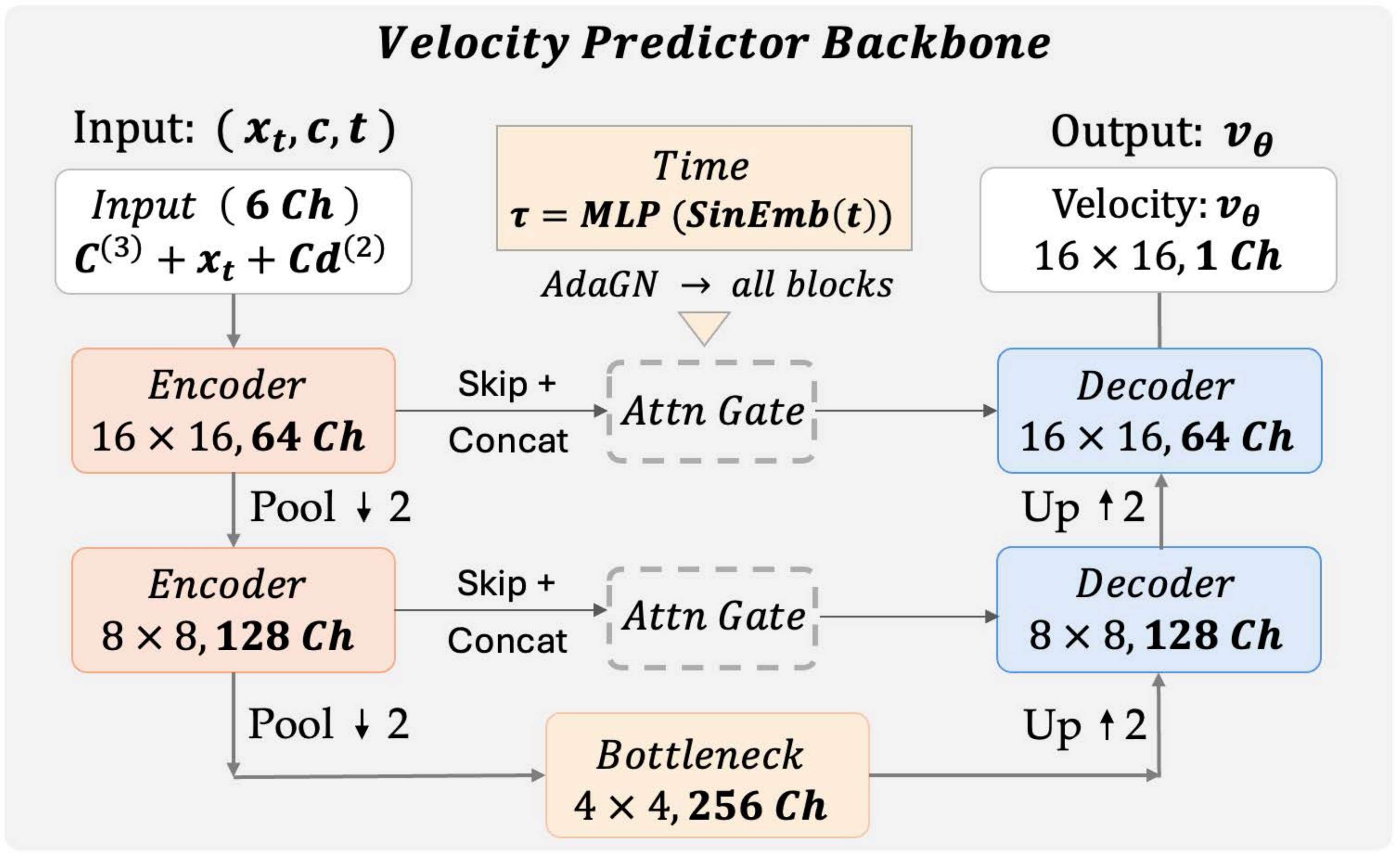}
    \caption{The velocity-predictor backbone $v_\theta$, a conditional
U-Net. Its input has six channels: the three context channels $c$
(known obstacles, agent position, unseen fog), the noisy heatmap $x_t$,
and two coordinate channels $c_d$. Conditioned also on flow time $t$, it
predicts the flow-matching velocity. Skip connections pass through
attention gates, and a time embedding $\tau$ conditions every residual
block via AdaGN.}
    \label{fig:backbone}
\end{figure}
\begin{figure}[!t]
    \centering
    \includegraphics[width=\columnwidth]{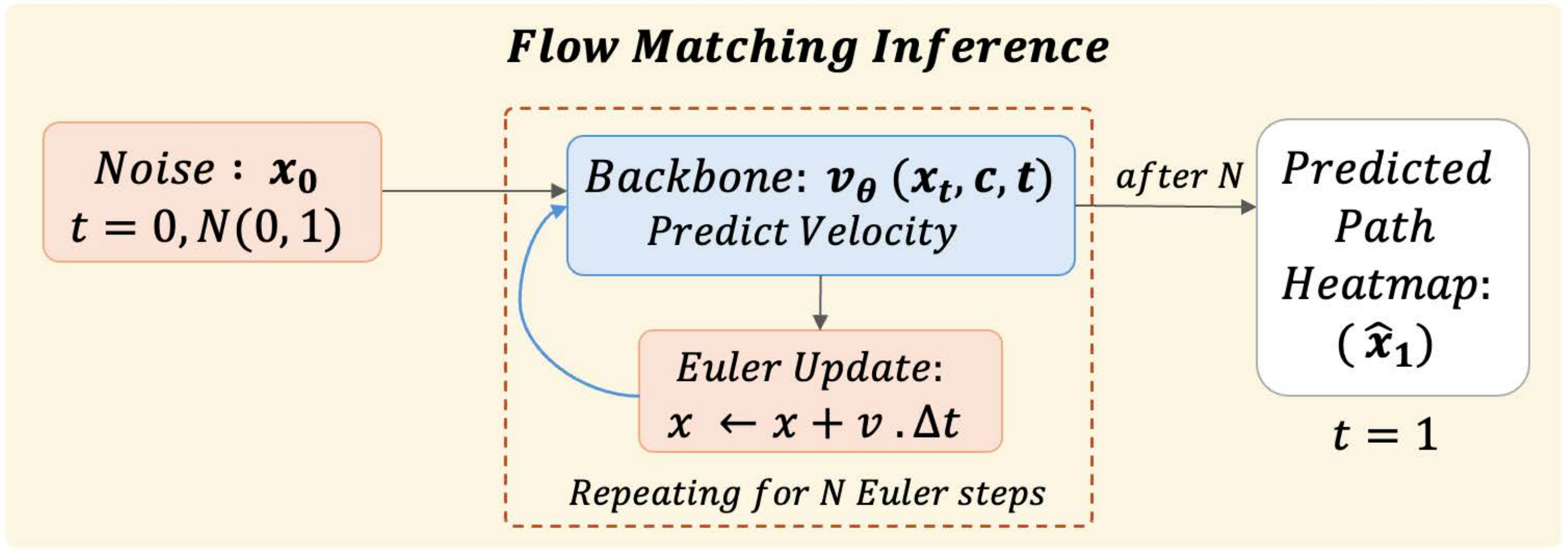}
    \caption{Flow-matching inference. Starting from Gaussian noise
    $x_0\sim\mathcal{N}(0,I)$, the backbone $v_\theta$ predicts a
    velocity and an Euler step updates the state. This repeats for $N$
    steps, conditioned throughout on the fixed context $c$, yielding the
    predicted path heatmap $\hat{x}_1$.}
    \label{fig:inference}
\end{figure}

\subsection{Flow-Matching Formulation}

\begin{figure*}[t]
    \centering
    \includegraphics[width=\textwidth]{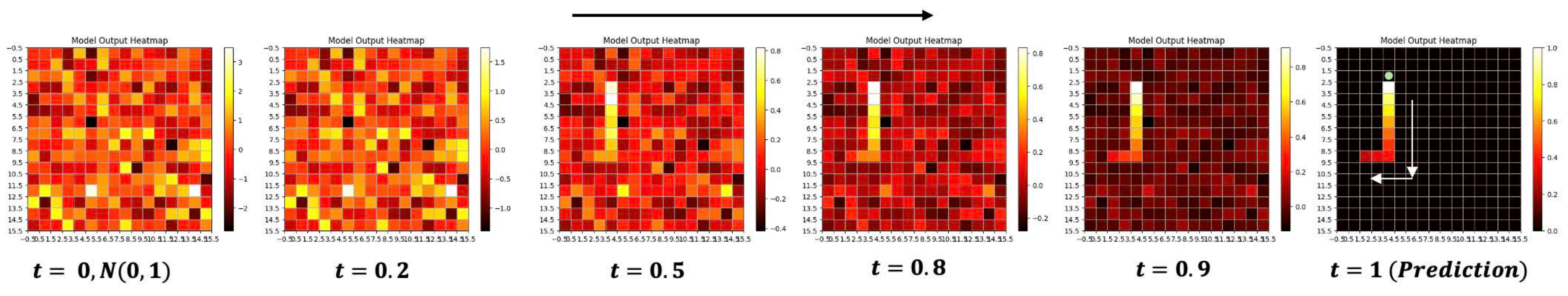}
    \caption{Flow-matching inference on a $16\times16$ map. From Gaussian
    noise at $t=0$, the learned velocity field is integrated over Euler steps
    to $t=1$, condensing into a path-probability heatmap. Note how a coherent
    route emerges from noise in only a few steps. By $t=1$ the heatmap
    concentrates sharply along a single corridor and recovers the direction
    of travel (white arrows), which the planner follows. The green dot marks
    the agent's current position.}
    \label{fig:flow_example}
\end{figure*}

We generate the heatmap with rectified flow. Let $x_1$ be a comet-tail
target and $x_0 \sim \mathcal{N}(0, I)$ a noise sample of the same shape as the grid input (Figure~\ref{fig:flow_example}). The two are joined by the linear interpolant
\begin{equation}
    x_t = t\,x_1 + (1-t)\,x_0, \qquad t \in [0,1],
\end{equation}
along which the velocity is constant and equal to $x_1 - x_0$. A network
$v_\theta$ predicts this velocity from the noisy sample, the timestep,
and the context $c$, trained by
\begin{equation}
    \mathcal{L}(\theta) = \mathbb{E}_{x_0, x_1, c, t} \left[ \left\| v_\theta(x_t, c, t) - (x_1 - x_0) \right\|^2 \right]
\end{equation}
At inference we draw $x_0 \sim \mathcal{N}(0, I)$ and integrate the
learned field from $t=0$ to $1$ to obtain a clean heatmap.
Conditioning on $c$ adapts the generated route to the current
observation.

\begin{figure}[t]
    \centering
    \includegraphics[width=\columnwidth]{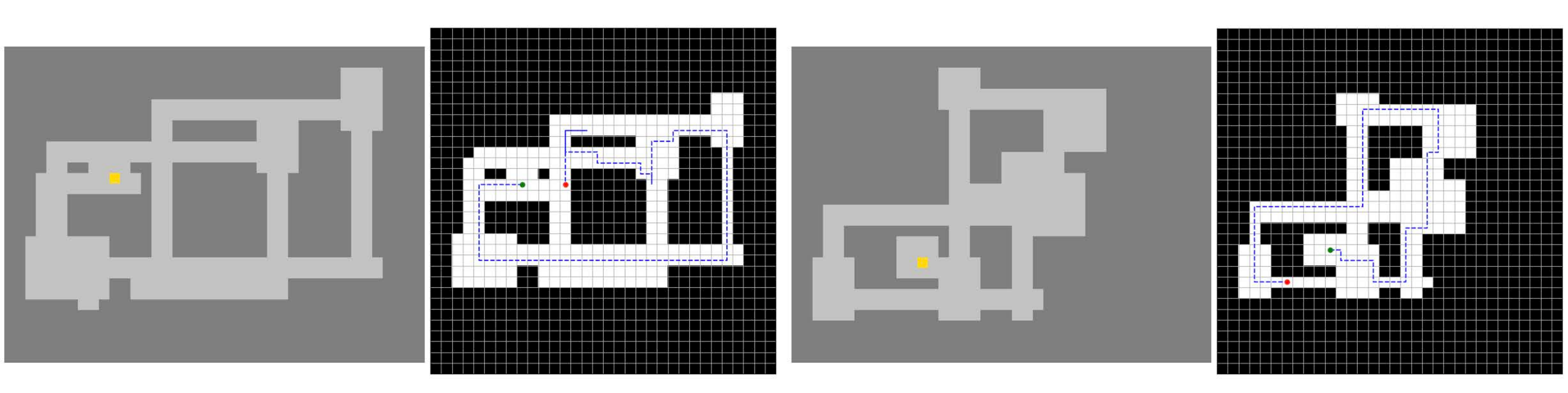}
    \caption{From benchmark maps to our setting. For two environments, the
    original $640\times480$ map (grey, yellow start) beside its $32\times32$
    downsampled version on which FLEX runs.}
    \label{fig:downsample}
\end{figure}

\begin{table}[t]
\centering
\small
\setlength{\tabcolsep}{3pt}
\begin{tabular}{lcccc}
\toprule
 & Env. & Grid size & Visibility & Vision range \\
\midrule
{Regime 1 (R1)} & Simple & $16{\times}16$ & LOS4 & unbounded \\
{Regime 2 (R2)} & With holes & $16{\times}16$ & Circular & $8$ \\
{Regime 3 (R3)} & With holes & $32{\times}32$ & Circular & $3$ \\
\bottomrule
\end{tabular}
\caption{The three evaluation regimes.}
\label{tab:regimes}
\end{table}

\subsection{Network Architecture}
The velocity field $v_\theta(x_t, c, t)$ is a conditional U-Net
(Figure~\ref{fig:backbone}) with grid-sized input and output, so its
prediction stays in the same image space as the target.

\paragraph{Input.}
The noisy heatmap $x_t$ and the three context channels of $c$ are
concatenated with two coordinate channels holding each cell's row and
column, scaled to $[-1, 1], $, following CoordConv ~\cite{liu2018coordconv}, giving a six-channel
input.

\paragraph{Backbone.}
It follows a standard encoder--decoder design with
skip connections (Figure~\ref{fig:backbone}). The encoder pools to a $4\times4$ bottleneck that spans the whole map, twice
for $16\times16$ grids and three times for $32\times32$.  Each stage is a pre-activation residual block with GroupNorm,
SiLU, and convolution.

\paragraph{Time conditioning.}
A sinusoidal embedding of $t$ passes through an MLP to give a time
vector $\tau$, which conditions every residual block through adaptive
group normalization~\cite{dhariwal2021diffusion}:
\begin{equation}
    \mathrm{AdaGN}(h, \tau) = \big(1 + s_\ell(\tau)\big) \odot \mathrm{GN}(h) + b_\ell(\tau),
\end{equation}
where $s_\ell(\tau)$ and $b_\ell(\tau)$ are per-channel scale and shift
from a linear layer at block $\ell$. The model has about $2.2$M
parameters at $16\times16$ and $8.5$M at $32\times32$.

\paragraph{Attention gates and output.}
Attention gates on the skip connections let the decoder emphasize the
most relevant encoder features, and a final $1\times1$ convolution
outputs the single-channel velocity. The model has about $2.2$M
parameters at $16\times16$ and $8.5$M at $32\times32$.

\subsection{Online Inference and Planning}
\label{subsec:online_inference_and_planning}
At deployment only the trained model and the planner run. Each step has
two stages: sample a heatmap from the current observation, then choose a
move.
Given the current context $c$, we draw $x_0 \sim \mathcal{N}(0, I)$ and
integrate $v_\theta$ from $t=0$ to $t=1$ with $N = 10$ Euler steps
(Figure~\ref{fig:inference}). A single sample
reflects one plausible route, so we draw $n$ samples from independent
noise and average them into $\bar{x}$. Where the optimal route is
unambiguous the samples agree and $\bar{x}$ is sharp; where the route
can branch, the samples spread and $\bar{x}$ carries mass on each
option (Figure~\ref{fig:multimodality}).
\vtxt{this is a great observation. Please take a note, and after the deadline, let's talk about how we might directly take advantage of this? My hunch is that when the optmimal action  is ambiguous, we shouldn't follow the ground truth} \pk{Sure}

\paragraph{Greedy planner.}
Let $\mathcal{N}(p)$ be the free 4-neighbors of the current cell $p$, and
$n(u)$ the number of times cell $u$ has been visited. The planner steps
to the neighbor with the highest heatmap value, penalized by revisits:
\begin{equation}
    p' = \operatorname*{arg\,max}_{u \in \mathcal{N}(p)}
    \big[\, \bar{x}(u) - \eta\, n(u) \,\big],
\label{eq:grreedy_planner}
\end{equation}
where $\eta$ weights the penalty. Local guidance can stall once the agent
has cleared its surroundings. When a cell is visited more than three
times ($n(u) > 3$), we route the agent along the shortest known-free path
to the frontier the model scores highest, and resume sampling once new
area is revealed.

\begin{figure*}[!t]
\centering
\includegraphics[width=\textwidth]{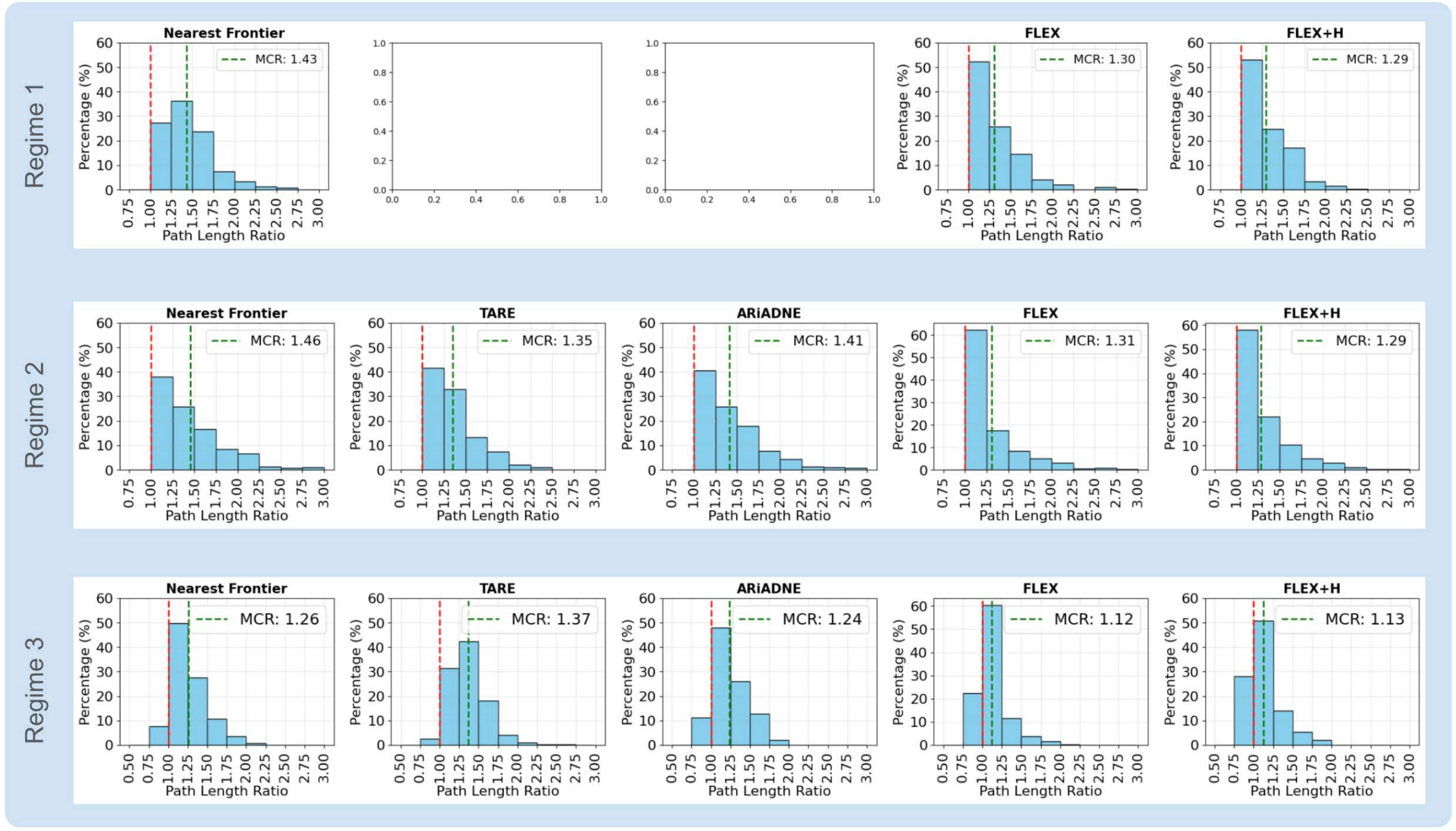}
\caption{Per-instance competitive ratios (predicted /
ground-truth path length) distribution across grids, per regime and method. The
red line marks the offline optimum ($1.0$). Green line is the
mean (MCR). FLEX concentrates near $1.0$ with a
short tail giving the overall best performance. Addition of heuristic (FLEX+H) yields a slight improvement over the learned model. TARE and ARiADNE are omitted from Regime~1, as their sensor models do not support its unbounded LOS4 vision. }
\label{fig:histograms}
\end{figure*}

\paragraph{Frontier-guided planning (FLEX+H).}
As an extension, we also score each frontier $f$ by combining the
model's belief with the travel cost, and commit to the highest-scoring
one:
\begin{equation}
    \operatorname{score}(f) =
    \bar{p}(f)\,\cdot\,
    \exp\!\left(-\lambda\,\frac{d(f)}{H + W}\right),
    \label{eq:frontier_planning}
\end{equation}
where $\bar{p}(f)$ is the mean of $\bar{x}$ along the path to $f$, $d(f)$
its length, and $\lambda$ the distance penalty. This variant performed
comparably to the greedy planner, with only marginal improvement
(Table~\ref{tab:results}, Figure~\ref{fig:histograms}). We therefore report it as an optional extension to our method.

\paragraph{Termination.}
Exploration ends at the first step $T$ at which every reachable floor
cell has been observed, that is, when \ $\mathcal{F} \subseteq V(P_T)$, where $P_T$
is the path travelled up to step $T$ and $V(P_T)$ is the set of cells
observed along it.
\pk{Q. Although the ground truth is not accessible in real-world deployments, many other papers have used this same termination condition, TARE, ARiADNE both. 
Should I also include the online termination condition, that is: We terminate when no frontiers are left. Then should I also include separate results for that? }

\vtxt{ideally both: for a head-to-head comparison, it's good to have the same conditions as much as possible. But also in practice we need an online decision rule. Is the performance very different?} \pk{There is noticiable difference. Around 10\% increment in MCR. } \vtxt{for now, let's just list both but we should look into it and identify the cause for this discrepancy
} \pk{As we decided, we will include these in supplement materials}

\begin{table*}[t]
\centering
\small
\setlength{\tabcolsep}{4pt}
\begin{tabular}{l cc cc cc cc cc c}
\toprule
& \multicolumn{2}{c}{Nearest Frontier} & \multicolumn{2}{c}{TARE}
& \multicolumn{2}{c}{ARiADNE} & \multicolumn{2}{c}{\textbf{FLEX}}
& \multicolumn{2}{c}{\textbf{FLEX+H}} & Offline GT \\
\cmidrule(lr){2-3}\cmidrule(lr){4-5}\cmidrule(lr){6-7}\cmidrule(lr){8-9}\cmidrule(lr){10-11}
& Len & MCR & Len & MCR & Len & MCR & Len & MCR & Len & MCR & Len \\
\midrule
Regime 1 & 50.8\,($\pm$16) & 1.43 & -- & -- & -- & -- & 48.2\,($\pm$17) & 1.30 & 47.4\,($\pm$16) & \textbf{1.29} & 37.2\,($\pm$12) \\
Regime 2 & 30.4\,($\pm$13) & 1.46 & 29.3\,($\pm$14) & 1.35 & 29.0\,($\pm$16) & 1.41 & 28.7\,($\pm$16) & 1.31 & 28.0\,($\pm$14) & \textbf{1.29} & 22.2\,($\pm$10) \\
Regime 3 & 61.8\,($\pm$17) & 1.26 & 66.3\,($\pm$15) & 1.37 & 60.7\,($\pm$16) & 1.24 & 55.7\,($\pm$16) & \textbf{1.12} & 55.8\,($\pm$16) & 1.13 & 49.6\,($\pm$12)$^\dagger$ \\
\bottomrule
\end{tabular}
\caption{Path length (mean $\pm$ std) and mean competitive
ratio (MCR) across the three regimes. Lower is better. Offline GT is the length of the offline solver's route on the test maps. MCR is the mean
of per-instance ratios (Eq.~\eqref{eq:mcr}) and so differs from the ratio of mean lengths.
$^\dagger$At $32\times32$ the ground truth is near-optimal rather than
exact, so Regime~3 ratios use a looser reference.}
\label{tab:results}
\end{table*}

\section{Datasets and Ground Truth}
\label{sec:datasets}
FLEX needs near-optimal watchman routes both as training targets and as
the denominator of the competitive ratio. We compute them offline on
fully known maps.

\paragraph{Offline solvers.}
For grids up to $16\times16$ we use the pivot-based $A^{*}$ search of
Seiref et al.~\cite{seiref2020wrp}, whose admissible Held--Karp
heuristic yields optimal routes at a cost exponential in the number of
pivots. For $32\times32$ grids, where exact search is intractable, a
bounded variant jumps between frontier watchers instead of single cells
and replaces the exact bound with a polynomial MST relaxation under
weighted $A^{*}$. Its routes are not provably optimal, so we treat them
as \emph{near-optimal}.

\paragraph{Regimes and map sources.}
The three regimes increase in difficulty (Table~\ref{tab:regimes}).
\emph{Regime~1} uses simple $16\times16$ grids with unbounded cardinal
(LOS4) vision. It trains on procedurally generated polygons and tests on
$300$ VisDiff polygons~\cite{2026visdiff}. \emph{Regime~2} uses
procedurally generated $16\times16$ grids with holes and circular vision
of radius $8$. \emph{Regime~3} uses the $640\times480$ exploration maps
of Chen et al.~\cite{chen2019selflearning}, downscaled by a factor of
$20$ to $32\times24$ and padded with walls to $32\times32$
(Figure~\ref{fig:downsample}), with circular vision of radius $3$. Each
regime has $300$ test maps, disjoint from the training maps.

\paragraph{Dataset construction.}
Each step of an offline route gives one training pair: the agent state
(observed cells and current position; Section~\ref{sec:problem_definition})
and the route's continuation as the target. A route of length $L$
therefore yields $L$ pairs, and we augment the data with the eight
symmetries of the square.

\section{Experiments}
\label{sec:experiments}
We evaluate FLEX across the three regimes of Table~\ref{tab:regimes}, comparing against classical and learned baselines on identical maps and
ground truth. We report the mean per-instance competitive ratio (MCR), together with its full distribution across polygons.

\subsection{Setup}
\paragraph{Baselines.}
We compare FLEX against three families of exploration methods.
\emph{Nearest Frontier}~\cite{yamauchi1997} that always heads to the closest
frontier. TARE, ~\cite{cao2021tare} that proposes a hierarchical exploration framework that maintains a dense local representation for detailed planning 
ARiADNE~\cite{cao2023ariadne} is a graph-based deep
RL policy and represents the learned state of the
art. All methods are run on the same maps, use the same visibility
model per regime, and are scored against the same offline ground truth. All 3 Regimes have 300 test maps

\paragraph{Implementation details.}
At inference we draw $8$ samples and integrate the flow with $10$ Euler
steps, using a comet-tail Eq.~\eqref{eq:comet_tail} with discount
$\gamma=0.85$. FLEX+H extension uses distance penalty $\lambda=3$
(Eq.~\eqref{eq:frontier_planning}). Models train with
AdamW~\cite{loshchilov2019adamw} under a OneCycleLR
schedule~\cite{smith2019superconvergence} (cosine, $10\%$ warm-up) for
$10$ epochs, with an exponential moving average of the weights (decay
$0.999$). R1--2 use horizon $K=8$, learning rate $10^{-3}$, and
batch size $64$. R3 uses $K=4$, $5\times10^{-4}$, and $32$. All
experiments run on an NVIDIA A100 (40\,GB) under Linux with PyTorch~2.12.
Inference was also verified on an Apple M2 Max (38-core GPU) using 
PyTorch MPS backend.

\begin{table}[t]
\centering
\setlength{\tabcolsep}{5pt}
\begin{tabular}{llccc}
\toprule
 & & MCR & Path len & Offline GT Ref.\\
\midrule
\multirow{2}{*}{Regime 2} & DARE & $1.37$ & $35.5\,(\pm 18)$ & $30.9\,(\pm 16)$ \\
 & FLEX & $\mathbf{1.31}$ & $28.7\,(\pm 16)$ & $22.2\,(\pm 10)$ \\
\midrule
\multirow{2}{*}{Regime 3} & DARE & $1.19$ & $71.6\,(\pm 21)$ & $61.9\,(\pm 15)$ \\
& FLEX & $\mathbf{1.12}$ & $55.7\,(\pm 16)$ & $49.6\,(\pm 12)$ \\
\bottomrule
\end{tabular}
\caption{FLEX vs DARE on the same $300$ test maps per regime. Each
method is scored against the offline reference it was trained on (Offline GT).
FLEX's reference is tighter in both regimes, yet FLEX attains a lower MCR.}
\label{tab:dare}
\end{table}

\subsection{Evaluation}

We first assess the model in isolation, before it drives full
exploration. We measure how often the model's
predicted heatmap points to the correct immediate move. On a held-out
test set of $10\text{k}$ states drawn from $200$ maps, the brightest free
neighbor of $\bar{x}$ matches the offline route's next cell around $80\%-85\%$
of the time. The model is accurate 1-step guide. \pk {Q. Should I elaborate this more ?} \vtxt{I think this is fine. If you want to improve it further: this section reads like there is more to the analysis --maybe into k steps-- but it ends abruptly. Did you mean to do any additional analysis? \pk{No there is no plan. It's to show its next action performance is good on our data}}
\paragraph{Competitive Ratio.}
Table~\ref{tab:results} reports mean path lengths and mean per-instance
competitive ratios against the offline optimum.
Figure~\ref{fig:histograms} shows the corresponding distributions. All
results use $300$ grids per regime. FLEX attains the lowest mean
competitive ratio in every regime: $1.30$, $1.31$, and $1.12$ for
Regimes~1, 2, and~3, against $1.43$, $1.46$, and $1.26$ for the nearest
frontier baseline. Against the learned baseline ARiADNE, available in
Regimes~2 and~3, FLEX improves the mean ratio from $1.41$ to $1.31$ and
from $1.24$ to $1.12$ respectively. Across all regimes
FLEX concentrates its mass in the $1.0$--$1.25$ band and has a short
right tail, whereas the frontier and RL baselines
sit higher and spread further.

\begin{figure}[t]
    \centering
    \includegraphics[width=\columnwidth]{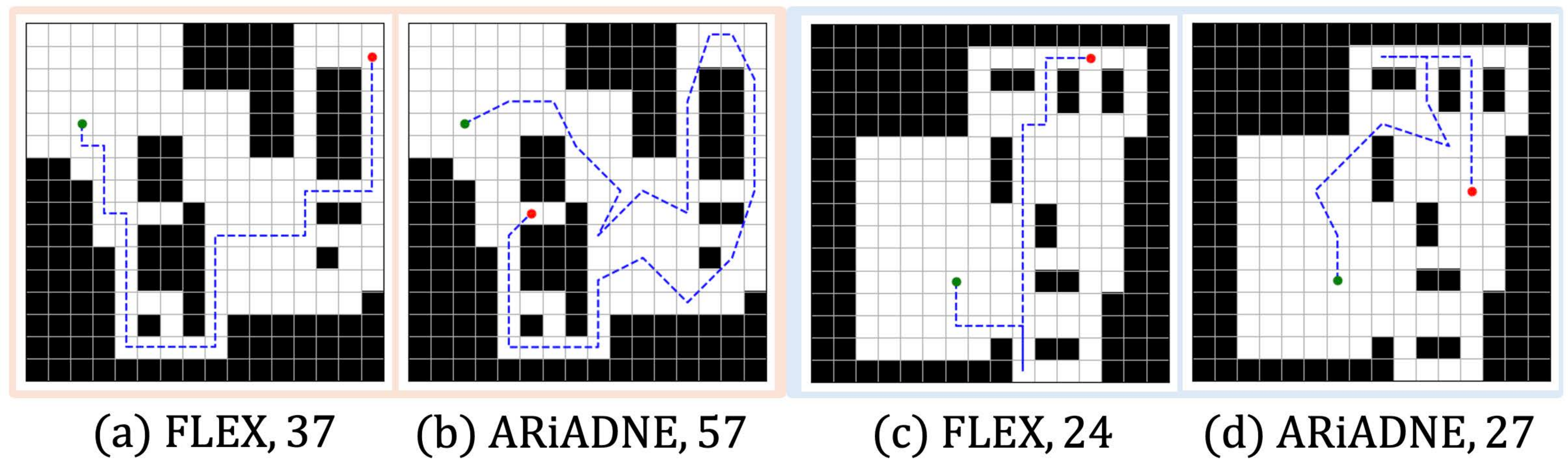}
    \caption{Qualitative comparison on two Regime-2 maps explored by FLEX (a, c) and ARiADNE (b, d). Numbers are path length to full coverage (lower is
    better).}
    \label{fig:qual_16}
\end{figure}

\begin{figure}[t]
    \centering
    \includegraphics[width=\columnwidth]{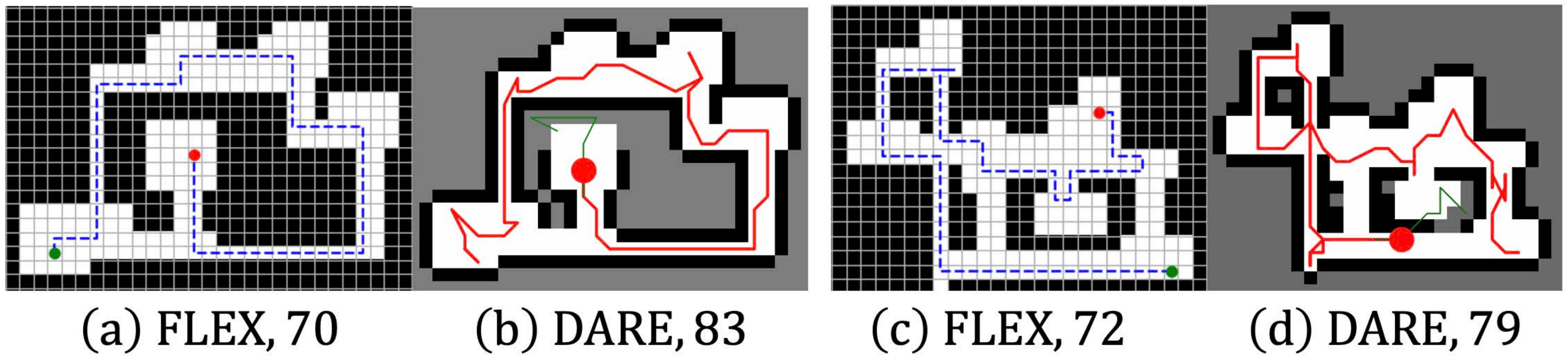}
    \caption{Exploration paths for FLEX (a,c) and DARE (b,d) on two Regime 3
maps. FLEX has shorter path lengths.}
\label{fig:dare_qual}
\end{figure}

The three regimes also differ in how their ground truth is obtained,
which shapes how the ratios should be read. The grid WRP is NP-hard in the presence of obstacles~\cite{seiref2020wrp}, so
exact solutions are feasible only at small scales. At $16\times16$
(Regimes~1--2) our solver is near-exact, so a ratio of $1.0$ is a hard
floor and every method lies at or above it. At $32\times32$ (Regime~3)
exact search is intractable, and the reference is a sub-optimal path
that is slightly longer than the true optimum. The Regime~3 denominator
is therefore loose, and a well-behaved planner can occasionally reach
coverage in fewer steps than this reference. This shows in the Regime~3
distributions (Figure~\ref{fig:histograms}), where part of the mass for
FLEX falls below $1.0$. FLEX beats its own training target on over $20\%$
of maps. We read this not as surpassing the true optimum, which is
unknown at this scale, but as evidence that the learned prior captures
route structure well enough to generalise beyond its imperfect
supervision. \pk {This last paragraph needs review}\vtxt{you can emphasize that the problem is NP-hard when there are obstacles} \pk{done}

\paragraph{Comparison with DARE.}
FLEX and DARE~\cite{cao2025dare} are both trained by imitation of offline
reference paths, but they operate on different environment
representations, so their references are generated differently. DARE
plans over a sparse graph of candidate viewpoints, sampling nodes and
solving a travelling-salesman tour over the sampled subset. FLEX plans
over the dense occupancy grid. Because the two solve coverage on
different structures, each model is trained against its own reference.
On the same $300$ test maps per regime, our references are shorter
(Table~\ref{tab:dare}). Scored against its own reference, FLEX attains
$1.31$ and $1.12$ against $1.37$ and $1.19$ for DARE in Regimes~2 and~3,
which measures fidelity to supervision. To compare absolute path length, we score both methods against a
common reference, the best known route per map. FLEX then attains $1.31$
against $1.85$ for DARE in R2, and $1.12$ against $1.47$ in
R3. On maps where the two references agree within $10\%$ ($49$ in
R2 and $52$ in R3), FLEX leads with $1.18$ against
$1.69$ and $1.10$ against $1.23$.

\subsection{Ablations}
\label{sec:ablations}

\begin{table}[t]
\centering
\footnotesize
\setlength{\tabcolsep}{4pt}
\begin{tabular}{lll}
\toprule
Component & Setting & MCR \\
\midrule
Comet-tail Horizon $K$      & 1/\textbf{4}/8          & 1.16/1.12/1.13 \\
Samples $n$      & 1/4/\textbf{8}/16       & 1.158/1.127/1.121/1.115 \\
Euler steps $N$  & 1/\textbf{10}/50        & 1.124/1.121/1.121 \\
Discount $\gamma$& 0.5/0.7/\textbf{0.85}/1 & 1.135/1.122/1.121/1.131 \\

\bottomrule
\end{tabular}
\caption{Ablations on Regime~3. Each row changes one component from the
defaults (bold).}
\label{tab:ablations}
\end{table}

\paragraph{Parameters Ablation.} Table~\ref{tab:ablations} varies one component of FLEX at a time on
Regime~3 (defaults in bold). A single-step target ($K{=}1$) performs
worst, averaging more samples helps up to $n{=}8$, and FLEX
works best at the discount $\gamma$ near 0.85

\paragraph{Supervision versus sample diversity.}
A same-backbone U-Net that regresses the comet-tail heatmap 
reaches $1.126$, that is on par with FLEX ($1.122$), so most of
the gain comes from the comet-tail target. Flow matching adds sample
diversity: the best of $5$ FLEX runs reaches $1.055$, while the
deterministic regressor stays at $1.126$, though selecting the best run
requires an oracle unavailable online.





\section{Conclusions}

In this paper, we studied the online Watchman's Route Problem where the goal is to explore
an unknown grid environment under partial observability while minimising
travel. We showed that a generative model can be trained to solve it
effectively. Our method, FLEX, casts
next-move selection as image-space path prediction and learns it by flow
matching against near-optimal offline routes. Trained by supervision
alone, FLEX matched or outperformed both hand-designed heuristics and learned RL policies across three regimes of increasing difficulty.

FLEX has limitations. One is the availability of the ground truth.  The offline problem is NP-hard with obstacles, so at larger
scales we relied on a near-optimal reference for both training and
evaluation. Generating such references is computationally expensive, which forced us to focus on smaller environment sizes. 

There are several directions for future improvements: The learned prior could warm-start or
shape a reinforcement-learning policy, combining supervised structure
with reward-driven refinement. The method could extend to larger grids
and continuous spaces. Finally, the multiple predicted routes could
drive uncertainty-aware planning, rather than being averaged into a
single field.

\section*{Acknowledgments}

This work was supported in part by the National Science Foundation Awards NSF \#2548960 and \#2504906 and National Research Foundation of Korea (NRF) grant No. RS-2024-00462874

\bibliography{aaai2027}

@article{hoffmann2001polygon,
  title={The polygon exploration problem},
  author={Hoffmann, Frank and Icking, Christian and Klein, Rolf and Kriegel, Klaus},
  journal={SIAM Journal on Computing},
  volume={31},
  number={2},
  pages={577--600},
  year={2001},
  publisher={SIAM}
}

@article{chin1988optimum,
  title={Optimum watchman routes},
  author={Chin, Wei-Pang and Ntafos, Simeon},
  journal={Information Processing Letters},
  volume={28},
  number={1},
  pages={39--44},
  year={1988},
  publisher={Elsevier}
}

@inproceedings{isler2003local,
  title={Local exploration: online algorithms and a probabilistic framework},
  author={Isler, Volkan and Kannan, Sampath and Daniilidis, Kostas},
  booktitle={2003 IEEE International Conference on Robotics and Automation (Cat. No. 03CH37422)},
  volume={2},
  pages={1913--1920},
  year={2003},
  organization={IEEE}
}

@inproceedings{mitchell2013approximating,
  title={Approximating watchman routes},
  author={Mitchell, Joseph SB},
  booktitle={Proceedings of the twenty-fourth annual ACM-SIAM symposium on Discrete algorithms},
  pages={844--855},
  year={2013},
  organization={SIAM}
}

@inproceedings{seiref2020wrp,
  title={Solving the watchman route problem on a grid with heuristic search},
  author={Seiref, Shawn and Jaffey, Tamir and Lopatin, Margarita and Felner, Ariel},
  booktitle={Proceedings of the international conference on automated planning and scheduling},
  volume={30},
  pages={249--257},
  year={2020}
}

@inproceedings{yamauchi1997,
  author={Yamauchi, B.},
  booktitle={Proceedings 1997 IEEE International Symposium on Computational Intelligence in Robotics and Automation CIRA'97. 'Towards New Computational Principles for Robotics and Automation'}, 
  title={A frontier-based approach for autonomous exploration}, 
  year={1997},
  volume={},
  number={},
  pages={146-151},
  doi={10.1109/CIRA.1997.613851}}

@article{li2020drl,
    title={Deep reinforcement learning-based automatic exploration for navigation in unknown environment},
    author={Li, Haoran and Zhang, Qichao and Zhao, Dongbin},
    journal={IEEE transactions on neural networks and learning systems},
    volume={31},
    number={6},
    pages={2064--2076},
    year={2019},
    publisher={IEEE}
}

@inproceedings{chen2019selflearning,
    title={Self-learning exploration and mapping for mobile robots via deep reinforcement learning},
    author={Chen, Fanfei and Bai, Shi and Shan, Tixiao and Englot, Brendan},
    booktitle={Aiaa scitech 2019 forum},
    pages={0396},
    year={2019}
}

@inproceedings{cao2023ariadne,
    author={Cao, Yuhong and Hou, Tianxiang and Wang, Yizhuo and Yi, Xian and Sartoretti, Guillaume},
    booktitle={2023 IEEE International Conference on Robotics and Automation (ICRA)}, 
    title={ARiADNE: A Reinforcement learning approach using Attention-based Deep Networks for Exploration}, 
    year={2023},
    pages={10219-10225},
    doi={10.1109/ICRA48891.2023.10160565}}

@inproceedings{liu2023rectified,
  title={Flow straight and fast: Learning to generate and transfer data with rectified flow},
  author={Liu, Xingchao and Gong, Chengyue and Liu, Qiang},
  booktitle={International conference on learning representations (ICLR)},
  year={2023}
}

@inproceedings{lipman2023flowmatching,
  title={Flow matching for generative modeling},
  author={Lipman, Yaron and Chen, Ricky TQ and Ben-Hamu, Heli and Nickel, Maximilian and Le, Matthew},
  booktitle={The eleventh international conference on learning representations},
  year={2022}
}

@article{dhariwal2021diffusion,
  title={Diffusion models beat gans on image synthesis},
  author={Dhariwal, Prafulla and Nichol, Alexander},
  journal={Advances in neural information processing systems},
  volume={34},
  pages={8780--8794},
  year={2021}
}

@article{liu2018coordconv,
  title={An intriguing failing of convolutional neural networks and the coordconv solution},
  author={Liu, Rosanne and Lehman, Joel and Molino, Piero and Petroski Such, Felipe and Frank, Eric and Sergeev, Alex and Yosinski, Jason},
  journal={Advances in neural information processing systems},
  volume={31},
  year={2018}
}

@article{2026visdiff,
  title={VisDiff: SDF-Guided Polygon Generation for Visibility Reconstruction, Characterization and Recognition},
  author={Mahesh, Rahul Moorthy and Chao, Jun-Jee and Isler, Volkan},
  journal={Advances in Neural Information Processing Systems},
  volume={38},
  pages={66549--66580},
  year={2026}
}

@inproceedings{chen2020gnn,
    title={Autonomous exploration under uncertainty via deep reinforcement learning on graphs},
    author={Chen, Fanfei and Martin, John D and Huang, Yewei and Wang, Jinkun and Englot, Brendan},
    booktitle={2020 IEEE/RSJ international conference on intelligent robots and systems (IROS)},
    pages={6140--6147},
    year={2020},
    organization={IEEE}
}

@article{gonzalezbanos2002,
    title={Navigation strategies for exploring indoor environments},
    author={Gonz{\'a}lez-Banos, H{\'e}ctor H and Latombe, Jean-Claude},
    journal={The International Journal of Robotics Research},
    volume={21},
    number={10-11},
    pages={829--848},
    year={2002},
    publisher={SAGE Publications Sage UK: London, England}
}

@inproceedings{holz2010,
    title={Evaluating the efficiency of frontier-based exploration strategies},
    author={Holz, Dirk and Basilico, Nicola and Amigoni, Francesco and Behnke, Sven},
    booktitle={ISR 2010 (41st International Symposium on Robotics) and ROBOTIK 2010 (6th German Conference on Robotics)},
    pages={1--8},
    year={2010},
    organization={VDE}
}

@inproceedings{bircher2016nbvp,
    title={Receding horizon" next-best-view" planner for 3d exploration},
    author={Bircher, Andreas and Kamel, Mina and Alexis, Kostas and Oleynikova, Helen and Siegwart, Roland},
    booktitle={2016 IEEE international conference on robotics and automation (ICRA)},
    pages={1462--1468},
    year={2016},
    organization={IEEE}
}

@inproceedings{sun2022adadetector,
    title={Ada-detector: Adaptive frontier detector for rapid exploration},
    author={Sun, Zezhou and Wu, Banghe and Xu, Chengzhong and Kong, Hui},
    booktitle={2022 International Conference on Robotics and Automation (ICRA)},
    pages={3706--3712},
    year={2022},
    organization={IEEE}
}

@inproceedings{cao2021tare,
    title={TARE: A hierarchical framework for efficiently exploring complex 3D environments.},
    author={Cao, Chao and Zhu, Hongbiao and Choset, Howie and Zhang, Ji},
    booktitle={Robotics: Science and Systems},
    volume={5},
    pages={2},
    year={2021}
}

@inproceedings{yaffe2021suboptimal,
      title={Suboptimally solving the watchman route problem on a grid with heuristic search},
      author={Yaffe, Tamir and Skyler, Shawn and Felner, Ariel},
      booktitle={Proceedings of the International Symposium on Combinatorial Search},
      volume={12},
      pages={106--114},
      year={2021}
}

@inproceedings{bai2017deepsupervised,
    title={Toward autonomous mapping and exploration for mobile robots through deep supervised learning},
    author={Bai, Shi and Chen, Fanfei and Englot, Brendan},
    booktitle={2017 IEEE/RSJ International Conference on Intelligent Robots and Systems (IROS)},
    pages={2379--2384},
    year={2017},
    organization={IEEE}
}

@inproceedings{tai2016qlearning,
    title={A robot exploration strategy based on q-learning network},
    author={Tai, Lei and Liu, Ming},
    booktitle={2016 IEEE international conference on real-time computing and robotics (RCAR)},
    pages={57--62},
    year={2016},
    organization={IEEE}
}

@inproceedings{chaplot2020neuralslam,
  title     = {Learning to Explore Using Active Neural SLAM},
  author    = {Chaplot, Devendra Singh and Gandhi, Dhiraj and Gupta,
               Saurabh and Gupta, Abhinav and Salakhutdinov, Ruslan},
  booktitle = {International Conference on Learning Representations
               (ICLR)},
  year      = {2020}
}

@inproceedings{chaplot2020topological,
    title={Neural topological slam for visual navigation},
    author={Chaplot, Devendra Singh and Salakhutdinov, Ruslan and Gupta, Abhinav and Gupta, Saurabh},
    booktitle={Proceedings of the IEEE/CVF conference on computer vision and pattern recognition},
    pages={12875--12884},
    year={2020}
}

@inproceedings{shrestha2019mapprediction,
    title={Learned map prediction for enhanced mobile robot exploration},
    author={Shrestha, Rakesh and Tian, Fei-Peng and Feng, Wei and Tan, Ping and Vaughan, Richard},
    booktitle={2019 International Conference on Robotics and Automation (ICRA)},
    pages={1197--1204},
    year={2019},
    organization={IEEE}
}

@article{caolargescale2024,
      title={Deep reinforcement learning-based large-scale robot exploration},
      author={Cao, Yuhong and Zhao, Rui and Wang, Yizhuo and Xiang, Bairan and Sartoretti, Guillaume},
      journal={IEEE Robotics and Automation Letters},
      volume={9},
      number={5},
      pages={4631--4638},
      year={2024},
      publisher={IEEE}
}

@inproceedings{janner2022diffuser,
  title     = {Planning with Diffusion for Flexible Behavior Synthesis},
  author    = {Janner, Michael and Du, Yilun and Tenenbaum, Joshua B.
               and Levine, Sergey},
  booktitle = {International Conference on Machine Learning (ICML)},
  year      = {2022}
}

@inproceedings{carvalho2023mpd,
    title={Motion planning diffusion: Learning and planning of robot motions with diffusion models},
    author={Carvalho, Joao and Le, An T and Baierl, Mark and Koert, Dorothea and Peters, Jan},
    booktitle={2023 IEEE/RSJ International Conference on Intelligent Robots and Systems (IROS)},
    pages={1916--1923},
    year={2023},
    organization={IEEE}
}

@article{chi2023diffusionpolicy,
    title={Diffusion policy: Visuomotor policy learning via action diffusion},
    author={Chi, Cheng and Xu, Zhenjia and Feng, Siyuan and Cousineau, Eric and Du, Yilun and Burchfiel, Benjamin and Tedrake, Russ and Song, Shuran},
    journal={The International Journal of Robotics Research},
    volume={44},
    number={10-11},
    pages={1684--1704},
    year={2025},
    publisher={Sage Publications Sage UK: London, England}
}

@inproceedings{nguyen2025flowmp,
    title={Flowmp: Learning motion fields for robot planning with conditional flow matching},
    author={Nguyen, Khang and Le, An T and Pham, Tien and Huber, Manfred and Peters, Jan and Vu, Minh Nhat},
    booktitle={2025 IEEE/RSJ International Conference on Intelligent Robots and Systems (IROS)},
    pages={11291--11297},
    year={2025},
    organization={IEEE}
}

@article{chisari2024flowmatching,
    title={Learning Robotic Manipulation Policies from Point Clouds with Conditional Flow Matching},
    shorttile={PointFlowMatch},
    author={Chisari, Eugenio and Heppert, Nick and Argus, Max and Welschehold, Tim and Brox, Thomas and Valada, Abhinav},
    journal={Conference on Robot Learning (CoRL)},
    year={2024}
}

@inproceedings{mizuta2025cfmmpc,
    title={Unified Generation-Refinement Planning: Bridging Guided Flow Matching and Sampling-Based MPC for Social Navigation},
    author={Mizuta, Kazuki and Leung, Karen},
    booktitle={IEEE International Conference on Robotics and Automation (ICRA)},
    year={2026}
}

@inproceedings{cao2025dare,
    title={Dare: Diffusion policy for autonomous robot exploration},
    author={Cao, Yuhong and Lew, Jeric and Liang, Jingsong and Cheng, Jin and Sartoretti, Guillaume},
    booktitle={2025 IEEE International Conference on Robotics and Automation (ICRA)},
    pages={11987--11993},
    year={2025},
    organization={IEEE}
}

@inproceedings{loshchilov2019adamw,
    author    = {Ilya Loshchilov and Frank Hutter},
    title     = {Decoupled Weight Decay Regularization},
    booktitle = {7th International Conference on Learning Representations (ICLR)},
    year      = {2019},
    doi       = {10.48550/arXiv.1711.05101}
}

@inproceedings{smith2019superconvergence,
    title={Super-convergence: Very fast training of neural networks using large learning rates},
    author={Smith, Leslie N and Topin, Nicholay},
    booktitle={Artificial intelligence and machine learning for multi-domain operations applications},
    volume={11006},
    pages={369--386},
    year={2019},
    organization={SPIE}
}

\appendix
\onecolumn 

\begin{center}
    {\LARGE \bfseries Appendix}
    
\end{center}

\section*{Statistical Significance}
\label{app:significance}

We test whether FLEX's improvement over each baseline is statistically
significant. For every method we compute per-instance competitive ratios
on the same $300$ maps per regime, so the comparison is paired by map.
Because these ratios are not normally distributed, we use the
one-sided Wilcoxon signed-rank test, with the null hypothesis that FLEX
and the baseline have equal medians and the alternative that FLEX's
ratios are lower.

\begin{table}[ht]
\centering
\small
\begin{tabular}{llccc}
\toprule
Regime & Baseline & FLEX / base & FLEX wins & $p$ \\
\midrule
\multirow{3}{*}{R2}
 & Nearest Frontier & $1.31$ / $1.46$ & $58\%$ & $1.1{\times}10^{-7}$ \\
 & TARE             & $1.31$ / $1.35$ & $56\%$ & $1.2{\times}10^{-2}$ \\
 & ARiADNE          & $1.31$ / $1.41$ & $56\%$ & $1.0{\times}10^{-3}$ \\
\midrule
\multirow{3}{*}{R3}
 & Nearest Frontier & $1.12$ / $1.26$ & $72\%$ & ${<}\,10^{-10}$ \\
 & TARE             & $1.12$ / $1.37$ & $88\%$ & ${<}\,10^{-10}$ \\
 & ARiADNE          & $1.12$ / $1.25$ & $74\%$ & ${<}\,10^{-10}$ \\
\bottomrule
\end{tabular}
\caption{Paired one-sided Wilcoxon signed-rank tests of FLEX against each
baseline. ``FLEX / base'' gives mean competitive ratios; ``FLEX wins''
is the fraction of maps on which FLEX's ratio is lower. FLEX improves
significantly over every baseline in both regimes ($p < 0.05$).}

\label{tab:significance}
\end{table}

FLEX improves over every baseline at $p < 0.05$ in both regimes R2 and R3. The
margin is largest in Regime~3, where FLEX attains a lower ratio on
$72$--$88\%$ of maps. In Regime~2 the improvement is smaller per map
($56$--$58\%$) but still significant, driven by larger gains on the maps
FLEX wins.

FLEX and DARE are scored against different offline references, so we test
fidelity to supervision rather than a shared metric. On the same $300$
Regime-3 maps, we compare each method's ratio to the reference it was
trained on with a paired one-sided Wilcoxon signed-rank test. FLEX's
ratios are significantly lower than DARE's ($1.12$ versus $1.19$;
$p = 8.0 \times 10^{-5}$; FLEX better on $59\%$ of maps). FLEX therefore
tracks its supervision more closely than DARE tracks its own, despite
using the tighter reference.

\section*{Ablation}
\label{app:comet_horizon}
\paragraph{Study for Comet-Tail Horizon $K$}
\begin{figure}[ht]
    \centering
    \includegraphics[width=0.85\textwidth]{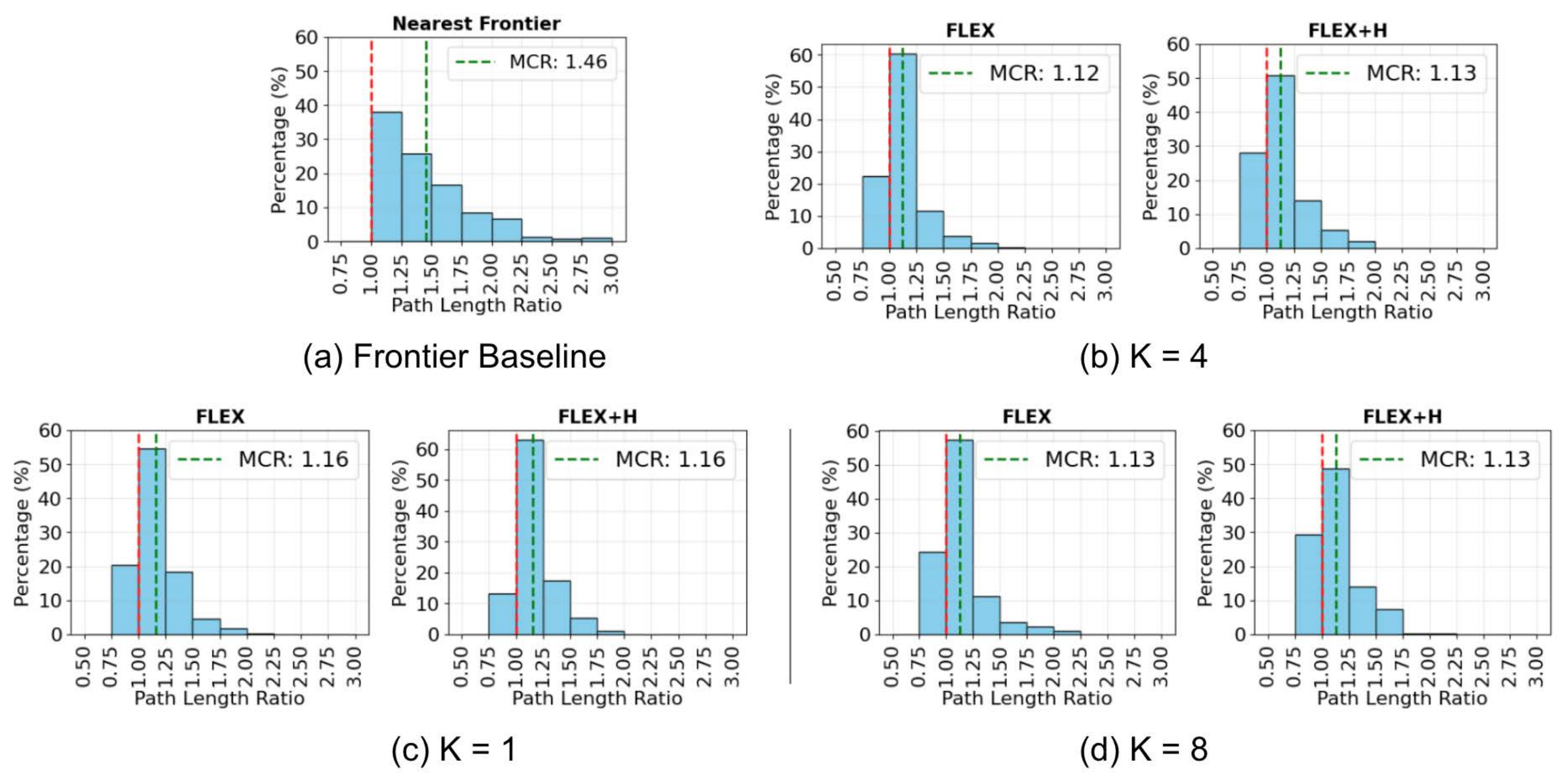}
    \caption{Effect of the comet-tail horizon $K$ on Regime~3, shown as
    distributions of per-instance competitive ratios. (a) the Nearest
    Frontier baseline; (b, c, d) FLEX and FLEX+H at $K=4$, $K=1$, and $K=8$.
    The red line marks $1.0$; the green line the mean (MCR). At $K=1$ the
    distribution sits higher and wider (MCR $1.16$). Extending the horizon to
    $K=4$ concentrates the mass near $1.0$ (MCR $1.12$), with $K=8$
    essentially unchanged. This shows that a multi-step comet-tail target
    outperforms a near-single-step one ($K=1$), with the benefit saturating
    once the horizon reaches the agent's vision range.}
    \label{fig:comet_ablation}
\end{figure}

\begin{table}[ht]
\centering
\small
\begin{tabular}{lccc}
\toprule
 & $K=1$ & $K=4$ & $K=8$ \\
\midrule
FLEX   & $57.4$ / $1.16$ & $\mathbf{55.7}$ / $\mathbf{1.12}$ & $55.6$ / $1.13$ \\
FLEX+H & $57.2$ / $1.16$ & $\mathbf{55.8}$ / $\mathbf{1.13}$ & $56.0$ / $1.13$ \\
\bottomrule
\end{tabular}
\caption{Effect of the comet-tail horizon $K$ on Regime~3 (path length /
MCR; lower is better). A single-step target ($K{=}1$) performs worst. The
benefit of a longer horizon saturates by $K{=}4$.  This is the range of vision of the agent in Regime 3.}
\label{tab:ablation_k}
\end{table}

The comet-tail target paints the next $K$ steps of the offline route
with exponentially decaying weight (Eq.~\ref{eq:comet_tail}). We ablate $K$ on Regime~3, comparing a near-single-step target ($K{=}1$) against longer horizons.
A single-step target ($K{=}1$) gives the weakest result, confirming that supervising only the next cell discards useful route information.
Extending the horizon to $K{=}4$ improves the ratio, after which the
benefit saturates. Notably, the best $K$ is close to the agent's vision range (radius $3$ in Regime~3). A horizon matched to how far the agent can see appears sufficient, since the model cannot benefit from predicting routes far beyond its current observation. We use $K{=}4$ for Regime~3 and $K{=}8$ for Regime~2. Figure~\ref{fig:comet_ablation} shows the corresponding ratio distributions.

\paragraph{Number of averaged samples.}
MCR drops sharply up to $n{=}4$ and only slightly after
(Table~\ref{tab:nrun}). Averaging reduces sampling noise in the heatmap, so
we use $n{=}8$ as a trade-off between accuracy and cost.

\paragraph{Number of Euler steps.}
FLEX is insensitive to $N$: MCR stays within $1.121$--$1.124$ from $1$ to
$50$ steps (Table~\ref{tab:euler}). A single step gives nearly the same MCR
at a tenth of the network cost.

\begin{table*}[ht]
\centering
\footnotesize
\setlength{\tabcolsep}{3pt}
\begin{minipage}[t]{0.48\textwidth}
\centering
\begin{tabular}{lcccccc}
\toprule
$n$ & 1 & 2 & 4 & \textbf{8} & 16 & 32 \\
\midrule
Path length & 56.22 & 55.43 & 54.64 & 54.57 & 54.41 & 54.55 \\
MCR         & 1.158 & 1.148 & 1.127 & 1.121 & 1.115 & 1.119 \\
$\Delta$    & $+0.036$ & $+0.027$ & $+0.006$ & -- & $-0.007$ & $-0.002$ \\
\bottomrule
\end{tabular}
\caption{Number of averaged samples $n$ (Regime~3, $N{=}10$).}
\label{tab:nrun}
\end{minipage}\hfill
\begin{minipage}[t]{0.48\textwidth}
\centering
\begin{tabular}{lcccccc}
\toprule
$N$ & 1 & 2 & 5 & \textbf{10} & 20 & 50 \\
\midrule
Path length & 54.80 & 54.88 & 54.52 & 54.57 & 54.65 & 54.62 \\
MCR         & 1.124 & 1.124 & 1.121 & 1.121 & 1.121 & 1.121 \\
$\Delta$    & $+0.003$ & $+0.003$ & $0.000$ & -- & $0.000$ & $0.000$ \\
\bottomrule
\end{tabular}
\caption{Number of Euler steps $N$ (Regime~3, $n{=}8$).}
\label{tab:euler}
\end{minipage}

\vspace{8pt}

\begin{minipage}[ht]{0.48\textwidth}
\centering
\begin{tabular}{lccccc}
\toprule
$\gamma$ & 0.5 & 0.7 & \textbf{0.85} & 0.95 & 1.0 \\
\midrule
Path length & 55.22 & 54.72 & 54.97 & 54.70 & 55.09 \\
MCR         & 1.135 & 1.123 & 1.121 & 1.128 & 1.131 \\
$\Delta$    & $+0.014$ & $+0.002$ & -- & $+0.007$ & $+0.010$ \\
\bottomrule
\end{tabular}
\caption{Comet-tail discount $\gamma$ (Regime~3), one trained model per value.}
\label{tab:gamma}
\end{minipage}\hfill
\begin{minipage}[t]{0.48\textwidth}
\centering
\setlength{\tabcolsep}{5pt}
\begin{tabular}{lcccc}
\toprule
Best of $k$ runs & 1 & 2 & 3 & 5 \\
\midrule
Regressor U-Net & 1.126 & 1.126 & 1.126 & 1.126 \\
FLEX            & 1.122 & 1.086 & 1.070 & 1.055 \\
\bottomrule
\end{tabular}
\caption{MCR of FLEX and a same-backbone regressor (Regime~3), taking the
best of $k$ independent explorations per map.}
\label{tab:passk}
\end{minipage}
\end{table*}

\paragraph{Flow matching vs Direct U-Net regression.}
We train the same U-Net to regress the comet-tail heatmap directly, with
the same target, data, optimizer, and checkpoint selection. In a single run
the two are at parity (Table~\ref{tab:passk}). Averaged flow samples
approximate the mean heatmap a regressor predicts, so most of FLEX's gain
over the baselines comes from the comet-tail formulation both share. Flow
matching adds diversity: independent FLEX runs follow different routes, and
the best of $k$ runs improves steadily with $k$, while the deterministic
regressor does not change. Best-of-$k$ selects runs after the fact, so it
measures the quality of the routes FLEX can generate, not single-run
performance.

\section*{Runtime}
\label{app:runtime}

Table~\ref{tab:runtime} reports the mean runtime of every method on the
$300$ test maps of Regimes~2 and~3, per decision and per complete
exploration. All methods run on a single CPU thread ([CPU model]) so that
they are compared on equal hardware. FLEX uses its default $n{=}8$ samples
and $N{=}10$ Euler steps.

\begin{table}[ht]
\centering
\small
\setlength{\tabcolsep}{3pt}
\begin{tabular}{l cc cc}
\toprule
& \multicolumn{2}{c}{Regime 2 ($16{\times}16$)} & \multicolumn{2}{c}{Regime 3 ($32{\times}32$)} \\
\cmidrule(lr){2-3}\cmidrule(lr){4-5}
Method & ms / dec. & s / path & ms / dec. & s / path \\
\midrule
Nearest frontier & 10.7  & 0.33  & 2.5   & 0.16 \\
TARE             & 221.1 & 4.38  & 165.1 & 8.22 \\
ARiADNE          & 77.3  & 1.08  & 16.3  & 1.70 \\
DARE             & 773.2 & 18.24 & 721.3 & 35.6 \\
\midrule
FLEX             & 182.5 & 4.76  & 662.2 & 34.5 \\
FLEX+H           & 128.3 & 3.55  & 561.1 & 30.7 \\
\bottomrule
\end{tabular}
\caption{Mean runtime per decision and per complete exploration on a
single CPU thread. FLEX uses $n{=}8$ samples and $N{=}10$ Euler steps.}
\label{tab:runtime}
\end{table}

DARE is the closest comparison: like FLEX, it is a generative model trained
on expert demonstrations that produces paths by iterative denoising (its
original configuration uses $100$ denoising steps~\cite{cao2025dare}).
FLEX is faster per decision in both regimes ($183$ vs.\ $773$\,ms and
$662$ vs.\ $721$\,ms), about $4\times$ faster per exploration in Regime~2,
and on par in Regime~3 ($34.5$ vs.\ $35.6$\,s). Nearest Frontier and
ARiADNE are faster, and TARE is comparable to FLEX in Regime~2 but faster
in Regime~3.

\section*{Unified Comparison with DARE}
\label{app:dare_unified}

Table~\ref{tab:dare} scores each method against its own offline reference,
which measures fidelity to supervision. To compare absolute exploration
quality, we also score both methods against one common reference per map:
the best known route, i.e., the shorter of our reference and DARE's.
Because DARE learns from a looser expert, part of a gap under this common
reference could come from supervision rather than the model. We therefore
also restrict to maps where the two references nearly agree, so the
experts are effectively equivalent; there, FLEX is scored against our
reference and DARE against its own.

\begin{table}[ht]
\centering
\footnotesize
\setlength{\tabcolsep}{3pt}
\begin{tabular}{lcccc}
\toprule
& \multicolumn{2}{c}{Regime 2} & \multicolumn{2}{c}{Regime 3} \\
\cmidrule(lr){2-3}\cmidrule(lr){4-5}
Reference & Maps & FLEX / DARE & Maps & FLEX / DARE \\
\midrule
Own              & 300 & $\mathbf{1.31}$ / $1.37$ & 300 & $\mathbf{1.12}$ / $1.19$ \\
Common           & 300 & $\mathbf{1.31}$ / $1.85$ & 300 & $\mathbf{1.12}$ / $1.47$ \\
Agree $\le 10\%$ & 49  & $\mathbf{1.18}$ / $1.69$ & 52  & $\mathbf{1.10}$ / $1.23$ \\
Agree $\le 5\%$  & 21  & $\mathbf{1.18}$ / $1.67$ & 26  & $\mathbf{1.13}$ / $1.24$ \\
\bottomrule
\end{tabular}
\caption{MCR of FLEX / DARE under three references. \emph{Own}: each
method against its own offline reference. \emph{Common}: both against the
best known route per map. \emph{Agree}: only maps where the two references
differ by at most the given amount.}
\label{tab:dare_unified}
\end{table}

Under the common reference, FLEX's advantage widens: MCR is $1.31$ vs.\
$1.85$ in Regime~2 and $1.12$ vs.\ $1.47$ in Regime~3, and FLEX is better
on $245/300$ and $277/300$ maps (paired one-sided Wilcoxon signed-rank
test, $p < 10^{-30}$ in both). On maps where the references agree, FLEX
still leads ($1.18$ vs.\ $1.69$ and $1.10$ vs.\ $1.23$ within $10\%$), so
the gap is not explained by DARE's looser expert alone. Both methods are
evaluated on the same test maps with the same visibility model. Regime~1
is omitted because its unbounded cardinal vision is not supported by
DARE's range-limited sensor model.

\section*{How Frequently Loop-Escape Mechanism is Triggered ?}
\label{app:loop_escape}
The greedy planner selects each move locally. From the current cell $p$ it steps to the free neighbour that maximises the revisit-penalised heatmap value (Eq~\eqref{eq:grreedy_planner})
Sometimes it stalls once the agent has cleared its immediate
surroundings and the nearest useful frontier lies elsewhere.

We add a recovery rule for these cases. When the agent revisits a cell
often enough to indicate a loop, $n(p) > 3$, or when only a single
frontier remains, the planner leaves greedy mode. It routes to the
frontier that the model scores highest,
\begin{equation}
    f^{*} = \operatorname*{arg\,max}_{f \in \mathcal{F}_{\mathrm{fr}}}
    \bar{x}(f),
\end{equation}
along the shortest known-free path computed by $A^{*}$, where
$\mathcal{F}_{\mathrm{fr}}$ is the current frontier set. Greedy sampling
resumes once new area is revealed.

The escape is a fallback, not the main driver of behaviour. We measure
how often it is triggered over the $300$ test maps of each regime.
It activates on $52/300$ maps ($17.3\%$) in Regime~2 and $40/300$ maps
($13.3\%$) in Regime~3. On the remaining $82.7\%$ and $86.7\%$ of maps,
the agent reaches full coverage from the learned heatmap alone. The
mechanism therefore corrects a small minority of runs, in which a purely
greedy planner would otherwise stall.


\section*{Architecture and Implementation Details}
\label{app:architecture}

This section specifies the FLEX model and its training in full, to
support reproduction. All values are taken from the released code.

\subsection{Network Overview}

FLEX predicts a velocity field with a conditional U-Net. The network is
an encoder--bottleneck--decoder with skip connections. It takes three
inputs: the context $c$ (the agent's partial observation), the noisy
path $x_t$ at flow time $t$, and the time $t$ itself. It returns the
predicted velocity $v_\theta(x_t, c, t)$, a single-channel map the same
size as the grid.

\begin{figure}[ht]
    \centering
    \includegraphics[width=\textwidth]{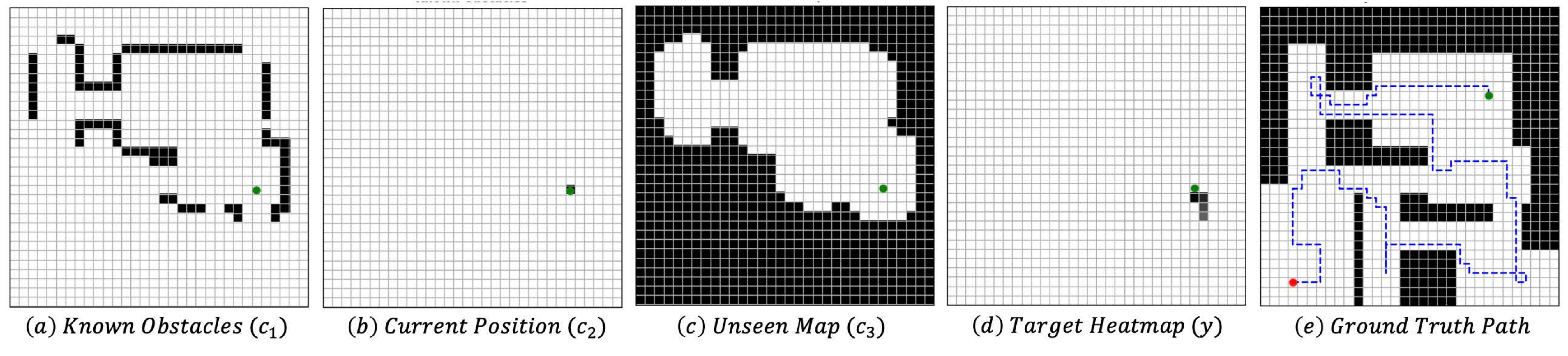}
    \caption{Construction of one training example. The model input is
    formed from three context channels: (a) known obstacles $c_1$, (b)
    the agent's current position $c_2$, and (c) the unseen region $c_3$
    (black is not-yet-observed). The supervision target (d) is the
    comet-tail heatmap $x_1$: the next few steps of the optimal route
    from the current position, weighted by exponentially decaying
    intensity. It is derived from the full offline-optimal route (e,
    dashed blue), computed on the ground-truth map by our solver. The
    green dot marks the current position; the red dot in (e) marks the
    route's end. Each state along the offline route yields one such
    training example.}
    \label{fig:training_data}
\end{figure}

\paragraph{Input channels.}
The network input is formed by concatenating, along the channel
dimension: the three context channels, the single noisy-path channel,
and two coordinate channels, for six channels in total.
\begin{itemize}
    \item $c_1$: known obstacles (obstacle $=1$, free $=0$), $c_2$: unseen region (not yet observed $=1$), $c_3$: the agent's current position
    \item $x_t$: the noisy path at flow time $t$.
    \item Two CoordConv channels: normalised $x$ and $y$ grids, each a
    linspace from $-1$ to $1$, appended so that convolutions can
    reason about absolute position~\cite{liu2018coordconv}.
\end{itemize}

\subsection{Parameters}

The encoder halves the resolution at each level with $2\times2$ max
pooling and doubles the channel width. For $16\times16$ maps the encoder
pools twice, $16\!\to\!8\!\to\!4$, so the $4\times4$ bottleneck spans the
whole map. For $32\times32$ maps we add one further level,
$32\!\to\!16\!\to\!8\!\to\!4$, so the bottleneck again spans the full
grid. Channel widths are $64, 128, 256$ (and $512$ at the extra
$32\times32$ level). The decoder mirrors the encoder with transposed
convolutions and concatenates skip connections from the matching encoder
stage.

\begin{table}[ht]
\begin{minipage}[t]{0.48\textwidth}
\centering
\small
\begin{tabular}{llcc}
\toprule
Stage & Operation & Res. & Ch. \\
\midrule
Input      & concat $c, x_t$, coords & $G$ & $6$ \\
\texttt{inc}   & residual block      & $G$ & $64$ \\
\texttt{down1} & pool $+$ residual   & $G/2$ & $128$ \\
\texttt{down2} & pool $+$ residual   & $G/4$ & $256$ \\
\texttt{down3}$^\ast$ & pool $+$ residual & $G/8$ & $512$ \\
\midrule
\texttt{up}$\times L$ & upsample, attend, residual & $\to G$ & $256\!\to\!64$ \\
\texttt{outc}  & $1\times1$ conv (zero-init) & $G$ & $1$ \\
\bottomrule
\end{tabular}
\caption{Layer structure for grid size $G$. The \texttt{down3} level
($^\ast$) is present only for $G=32$. $L$ is the number of decoder stages
($2$ for $16$, $3$ for $32$).}
\label{tab:arch}
\end{minipage}
\hfill
\begin{minipage}[t]{0.48\textwidth}
\centering
\small
\begin{tabular}{lccc}
\toprule
 & R1 & R2 & R3 \\
\midrule
Grid size            & $16$ & $16$ & $32$ \\
Comet-tail $K$       & $8$  & $8$  & $4$ \\
Discount $\gamma$    & $0.85$ & $0.85$ & $0.85$ \\
Learning rate        & $10^{-3}$ & $10^{-3}$ & $5{\times}10^{-4}$ \\
Batch size           & $64$ & $64$ & $32$ \\
Epochs               & $6$ & $6$ & $10$ \\
Weight decay         & $10^{-4}$ & $10^{-4}$ & $10^{-4}$ \\
EMA decay            & $0.999$ & $0.999$ & $0.999$ \\
\bottomrule
\end{tabular}
\caption{Training hyperparameters per regime.}
\label{tab:hyperparams}
\end{minipage}
\end{table}
\subsection{Planners} 
Algorithms~\ref{alg:greedy} and~\ref{alg:frontier} give the two planners.
Both read the predicted heatmap and stop on the coverage condition
$\mathcal{F} \subseteq V(P)$; they differ in how they turn the heatmap
into motion. The greedy planner (Algorithm~\ref{alg:greedy}) moves one
step at a time to the best-scoring free neighbour, with a revisit penalty
and an $A^{*}$ escape when it stalls. The frontier-guided planner
(Algorithm~\ref{alg:frontier}) instead scores whole frontiers by belief
and travel cost, then follows an $A^{*}$ path to the best one. The latter
is an optional extension and performs on par with the greedy planner.

\begin{figure}[ht]
\begin{minipage}[t]{0.45\textwidth}
\begin{algorithm}[H]
\caption{FLEX Greedy Planner}
\label{alg:greedy}
\begin{algorithmic}[1]
\STATE \textbf{Input:} start cell $p_0$, context $c$, revisit penalty $\eta$
\STATE \textbf{Output:} exploration path $P$
\STATE $p \gets p_0$, \; $P \gets (p_0)$, \; $n(u) \gets 0 \;\; \forall u$
\WHILE{$\mathcal{F} \not\subseteq V(P)$}
    \STATE update context $c$ from observations at $p$
    \STATE $\bar{x} \gets \frac{1}{n}\sum_{i=1}^{n} \text{ODE-sample}(c)$
    \STATE $n(p) \gets n(p) + 1$
    \IF{$n(p) > 3$}
        \STATE $f^{*} \gets \arg\max_{f \in \mathcal{F}_{\mathrm{fr}}} \bar{x}(f)$
        \STATE $p \gets$ follow $A^{*}$ to $f^{*}$ until new area is seen
    \ELSE
        \STATE $p \gets \arg\max_{u \in \mathcal{N}(p)}
            \big[\bar{x}(u) - \eta\, n(u)\big]$
    \ENDIF
    \STATE append $p$ to $P$
\ENDWHILE
\STATE \textbf{return} $P$
\end{algorithmic}
\end{algorithm}
\end{minipage}
\hfill
\begin{minipage}[t]{0.45\textwidth}
\begin{algorithm}[H]
\caption{FLEX+H Frontier-Guided Planner}
\label{alg:frontier}
\begin{algorithmic}[1]
\STATE \textbf{Input:} start cell $p_0$, context $c$, penalty $\lambda$
\STATE \textbf{Output:} exploration path $P$
\STATE $p \gets p_0$, \; $P \gets (p_0)$
\WHILE{$\mathcal{F} \not\subseteq V(P)$}
    \STATE update context $c$ from observations at $p$
    \STATE $\bar{x} \gets \frac{1}{n}\sum_{i=1}^{n} \text{ODE-sample}(c)$
    \STATE $\mathcal{F}_{\mathrm{fr}} \gets$ current frontiers
    \FORALL{$f \in \mathcal{F}_{\mathrm{fr}}$}
        \STATE $d(f) \gets$ length of $A^{*}$ path from $p$ to $f$
        \STATE $\text{score}(f) \gets \bar{p}(f)\cdot
            \exp\!\big(-\lambda\, d(f)/(H{+}W)\big)$
    \ENDFOR
    \STATE $f^{*} \gets \arg\max_{f} \text{score}(f)$
    \STATE follow $A^{*}$ to $f^{*}$, appending to $P$, replanning on map change
\ENDWHILE
\STATE \textbf{return} $P$
\end{algorithmic}
\end{algorithm}
\end{minipage}
\end{figure}


\vspace{3cm}

\section{Choice of Termination Condition}
\label{sec:termination_choice}

An online exploration agent must decide not only where to move, but when
to stop. This choice affects the reported path length, so we state it
explicitly and examine both options.

\paragraph{Coverage stop.}
Throughout the paper we use the \emph{coverage stop}. Exploration ends at
the first step $T$ at which every reachable floor cell has been observed,
\begin{equation}
    \mathcal{F} \subseteq V(P_T),
\end{equation}
where $V(P_T)$ is the set of cells observed along the path so far. This
condition uses the ground-truth extent of the free space. Although the
ground truth is not available to a robot at deployment, it is known at
test time and is the standard criterion for evaluating exploration
planners~\cite{cao2023ariadne, cao2021tare, cao2025dare, li2020drl}. Every competitive ratio we reported until now uses this stop.

\paragraph{Frontier stop.}
We also examine a fully online alternative, the \emph{frontier stop},
which requires no ground-truth knowledge. Exploration ends only when no
frontier remains, i.e.\ when the frontier set is empty,
\begin{equation}
    \mathcal{F}_{\mathrm{fr}} = \emptyset,
\end{equation}
where a frontier is a known-free cell adjacent to an unobserved cell.
This is the criterion a deployed robot would use, since it depends only
on the agent's own observations.
\begin{figure}[ht]
    \centering
    \includegraphics[width=\textwidth]{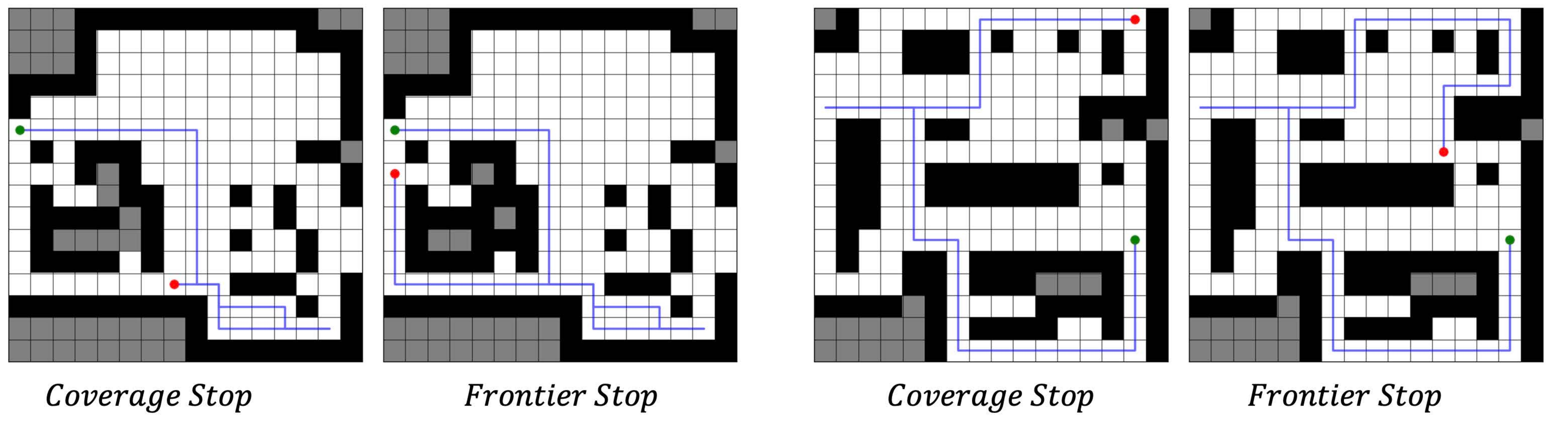}
    \caption{Two stopping criteria on same maps. Under \emph{coverage stop} (left of each pair), exploration ends as soon as
    every floor cell has been observed ($\mathcal{F}\subseteq V(P)$). Under \emph{frontier stop} (right), it continues until no frontier remains ($\mathcal{F}_{\mathrm{fr}} = \emptyset$), which adds travel to clear cells bordering the explored region even when they reveal no new floor. Green: start; red: final; blue: path.}
\label{fig:termination}
\end{figure}

\begin{figure}[!t]
    \centering
    \includegraphics[width=0.98\textwidth]{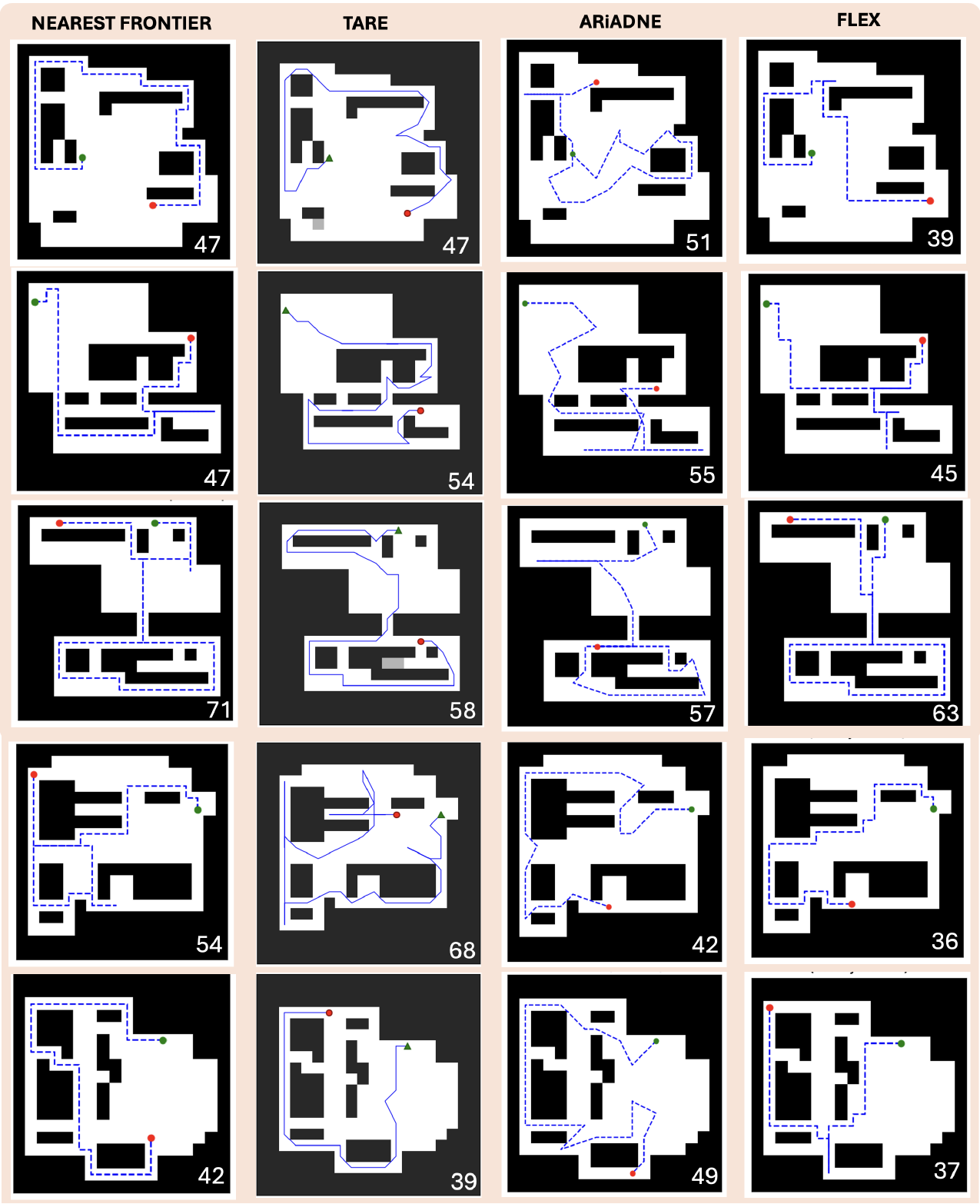}
    \caption{Comparison examples for Regime 2 (16 x 16) grid. Numbers at the bottom right of each grid represent path length.}
    \label{fig:example_16_16}
\end{figure}

\begin{figure}[!t]
    \centering
    \includegraphics[width=\textwidth]{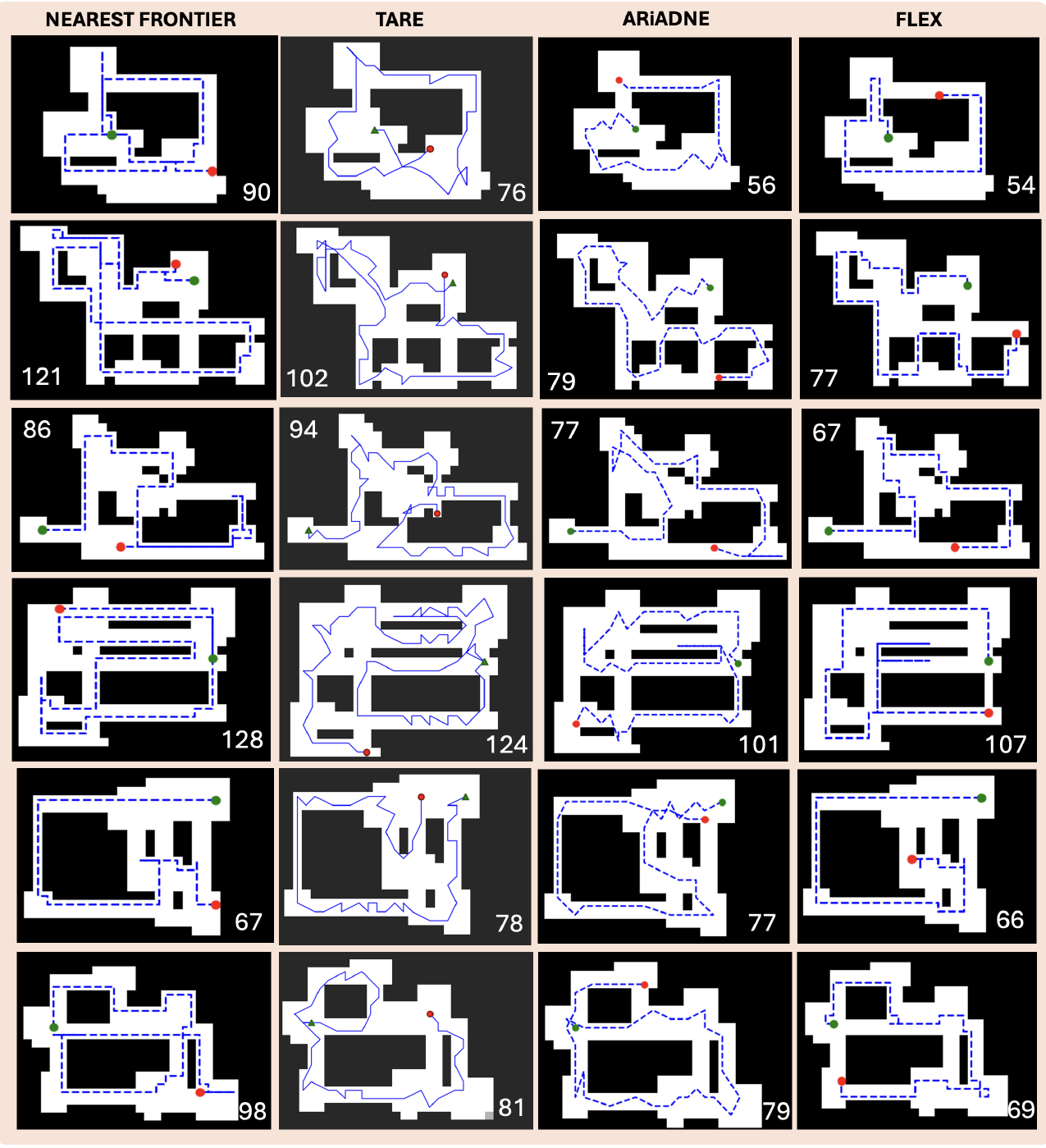}
   \caption{Comparison examples for Regime 3 (32 x 32) grid. Numbers at the bottom right of each grid represent path length. The green dot marks the start, the red dot the final position, and the blue coloured line the route travelled.}
    \label{fig:example_32_32}
\end{figure}

\paragraph{Why the two differ.}
The two criteria diverge when fog borders unseen walls. A free cell next
to unobserved space is a frontier, even if the unobserved space turns out
to be an obstacle. Under the coverage stop, the agent stops as soon as
all floor is seen. Under the frontier stop, it must additionally travel to
each such cell to confirm that the fog beyond is wall, revealing no new
floor. The frontier stop therefore never terminates earlier than the
coverage stop, and usually later. Figure~\ref{fig:termination} shows this
on two maps: the frontier-stop path (right of each pair) extends
noticeably beyond the coverage-stop path (left), clearing wall-adjacent
fog that yields no coverage.

\paragraph{Effect on the planners.}
The two criteria change only the stopping test of the planners in
Algorithms~\ref{alg:greedy} and~\ref{alg:frontier}; the move-selection
logic is identical. The coverage stop replaces the loop guard with
$\mathcal{F} \subseteq V(P)$, halting once all floor is observed. The
frontier stop replaces it with $\mathcal{F}_{\mathrm{fr}} \neq \emptyset$,
continuing while any frontier remains. In both algorithms, only this
single condition changes.

\begin{table}[ht]
\centering
\small
\begin{tabular}{lcc}
\toprule
 & Nearest Frontier & FLEX \\
\midrule
Regime 1 & $50.8\,(\pm16)$ / $1.40$ & $\mathbf{48.5}\,(\pm19)$ / $\mathbf{1.31}$ \\
Regime 2 & $31.5\,(\pm14)$ / $1.59$ & $\mathbf{31.0}\,(\pm16)$ / $\mathbf{1.50}$ \\
Regime 3 & $74.1\,(\pm20)$ / $1.50$ & $\mathbf{60.3}\,(\pm19)$ / $\mathbf{1.22}$ \\
\bottomrule
\end{tabular}
\caption{Path length (mean $\pm$ std) and MCR under \emph{frontier
stop}, where exploration continues until no frontier remains. Path
lengths are longer than under the coverage stop, as agents clear
wall-adjacent fog. FLEX remains ahead of the frontier heuristic in every
regime.}
\label{tab:frontier_stop}
\end{table}

\begin{figure}[ht]
    \centering
    \includegraphics[width=\textwidth]{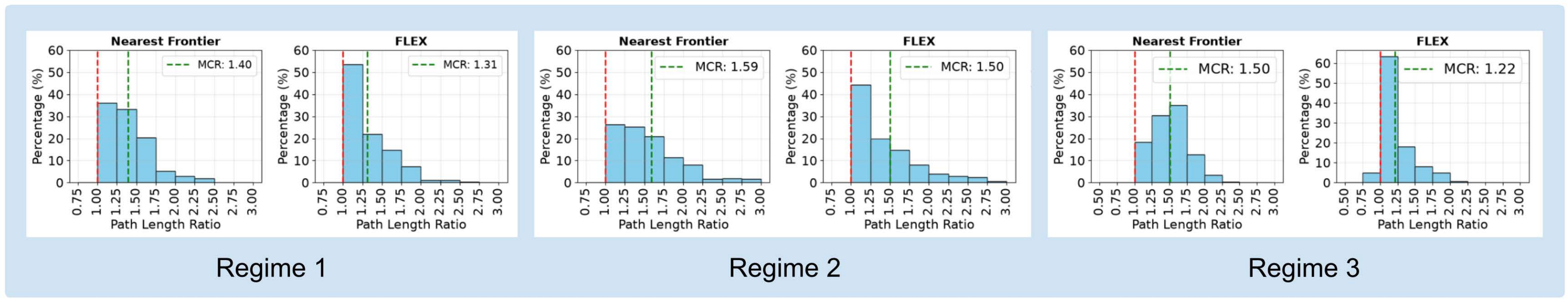}
    \caption{Distribution of per-instance competitive ratios under the
    \emph{frontier stop}, comparing the Nearest Frontier heuristic and
    FLEX across the three regimes.  FLEX concentrates
    its mass closer to $1.0$ than the frontier heuristic in every regime.
    The gap is largest in Regime~3, where FLEX attains MCR $1.22$ against
    $1.50$.}
    \label{fig:frontier_stop_hist}
\end{figure}

\paragraph{Significance under the frontier stop.}
FLEX's advantage persists under the frontier stop. On the same $300$ maps
per regime, a one-sided paired Wilcoxon signed-rank test on per-instance
ratios gives $p = 1.0\times10^{-3}$ in Regime~2 (FLEX better on $52\%$ of
maps) and $p = 1.6\times10^{-34}$ in Regime~3 (FLEX better on $84\%$).
Both are significant at $\alpha = 0.05$. As with the coverage stop, the
margin is far larger in Regime~3.

\section{Summary of supplementary results.}
The experiments in this appendix reinforce the findings of the main
paper. The horizon ablation confirms that a multi-step comet-tail target
outperforms a single-step one, with the benefit saturating at a horizon
comparable to the agent's vision range. The loop-escape mechanism is
shown to be a rare fallback, activating on a small minority of maps. The
significance tests establish that FLEX's improvement over every baseline
is statistically significant. Finally, the termination study shows that
FLEX retains its advantage under the fully online frontier stop. Together, these
results indicate that the gains reported in the main paper are consistent
across metrics, planners, and evaluation conditions. 

\end{document}